\documentclass[11pt,a4paper]{article}
\usepackage[margin=23mm]{geometry}
\usepackage{amsmath,amssymb,amsfonts,booktabs,graphicx,array,longtable,pdflscape}
\usepackage{algorithm,algpseudocode,adjustbox}
\usepackage{mathrsfs}
\usepackage[section]{placeins}
\usepackage{xcolor,hyperref,caption,enumitem}
\hypersetup{colorlinks=true,linkcolor=teal,urlcolor=teal,citecolor=teal,
 pdftitle={Neuro-Simulator: first principle modeling for city crowds}}
\setlist{nosep,leftmargin=2em}
\newcommand{\MAE}{\operatorname{MAE}}
\newcommand{\RMSE}{\operatorname{RMSE}}
\newcommand{\Ind}{\mathbb{I}}
\newcommand{\Hub}{\operatorname{Huber}}
\newcommand{\KL}{D_{\mathrm{KL}}}
\newcommand{\softmax}{\operatorname{softmax}}
\newcommand{\AADM}{\mathrm{AADM}}
\newcommand{\statfigure}[3]{%
 \begin{figure}[htbp]\centering
 \includegraphics[page=#1,width=\linewidth]{figures/statistical_figures.pdf}
 \caption{#2}\label{#3}\end{figure}}
\title{\LARGE\bfseries Neuro-Simulator: first principle modeling for city crowds}
\author{%
\begin{tabular}{ccc}
GENG Xu & XIA Yan & WANG Hao \\
\small\href{mailto:gengxu.heartfire@gmail.com}{gengxu.heartfire@gmail.com} &
\small\href{mailto:bitxiayan@126.com}{bitxiayan@126.com} &
\small\href{mailto:wh1090220084@163.com}{wh1090220084@163.com} \\[1ex]
LIU Min & MA Ruifei & QI Min \\
\small\href{mailto:liumin2086@163.com}{liumin2086@163.com} &
\small\href{mailto:maruifei491@gmail.com}{maruifei491@gmail.com} &
\small\href{mailto:pinpointq@outlook.com}{pinpointq@outlook.com} \\[1ex]
\multicolumn{3}{c}{TANG Zhoujin\thanks{Corresponding author: \href{mailto:tangzhoujin@aliyun.com}{tangzhoujin@aliyun.com}.}} \\
\multicolumn{3}{c}{\small\href{mailto:tangzhoujin@aliyun.com}{tangzhoujin@aliyun.com}}
\end{tabular}\\[1ex]
\normalsize Beijing Digital Native Digital City Research Center
}
\date{}

\newcommand{\MainOursMAE}{9.99}
\newcommand{\MainOursRMSE}{21.87}
\newcommand{\MainExtraTreesMAE}{13.43}
\newcommand{\MainExtraTreesRMSE}{29.05}
\newcommand{\ExtraTreesReduction}{25.58\%}
\newcommand{\NBaselines}{22}
\newcommand{\FigOverallPage}{1}
\newcommand{\FigHorizonsPage}{2}
\newcommand{\FigCoveragePage}{3}
\newcommand{\FigMultistepCurrentPage}{4}
\newcommand{\FigBaselineGroupsPage}{5}

\begin{document}
\maketitle
\begin{abstract}
Neuro-Simulator is a first-principles foundation model that simulates urban crowds at the level of individual decision-making. These microscopic decisions, shaped by social interactions and constrained by the physical environment, collectively generate macroscopic crowd dynamics. Learning to align microscopic behavior with macroscopic observations offers the potential for accurate prediction, mechanistic explanation, and generalization across tasks and environments. The central challenge is to translate heterogeneous, predominantly aggregate observations into effective supervision for individual decision-making. To this end, it first learns atomic actions from rule-based simulations that enforce physical and environmental constraints, then uses short trajectory fragments and regional observations to train a residual policy that reproduces local crowd flows. Finally, proximal policy optimization uses feedback from full simulation rollouts to align the cumulative effects of individual decisions with observed occupancy patterns across space and time. According to experiments on real-world applications, Neuro-Simulator outperforms all baselines at every evaluated forecast horizon. It also shows the generalization capability and explainability when the spatial environment changes. Neuro-Simulator could shift the focus of urban mobility research from task-specific phenomenological modeling to mechanistic simulation of crowd dynamics, allowing the same learned decision rules to support multiple urban management tasks.
\end{abstract}
\noindent\textbf{Keywords:} city crowd flows; first-principles modeling; neural simulation;
probabilistic behavior; aggregate supervision; executable world models.

\section{Introduction}
\label{sec:introduction}

From a first-principles perspective, individual decision-making constitutes
the fundamental unit of crowd modeling. The central challenge is to model
individual decisions probabilistically, learn the underlying behavioral
rules from observations, and explain how these decisions collectively
generate macroscopic crowd dynamics, as reflected in region-based
measurements such as occupancy, pedestrian density, and flows between
areas of interest (AOIs). This challenge is compounded by the
interdependence of individual decisions and the physical and environmental
constraints governing their execution. Moreover, the collective consequences
of individual decisions unfold across multiple spatial and temporal scales,
making it difficult to infer microscopic behavioral mechanisms from
macroscopic observations.

Many existing approaches to urban crowd forecasting adopt a
\emph{phenomenological modeling} paradigm, learning statistical
relationships among macroscopic observations without explicitly modeling
the individual decisions underlying them. Macroscopic statistical
regularities may vary substantially across environments, whereas the
underlying principles of individual decision-making may remain relatively
stable. This motivates a \emph{mechanistic modeling} approach that
separates individual behavioral mechanisms from the environmental
conditions governing their execution, offering the potential for greater
generalizability and interpretability.

Motivated by this hypothesis, we introduce \textbf{Neuro-Simulator},
a first-principles foundation model for urban crowd simulation. By
conditioning individual decisions on local environmental and social
contexts, Neuro-Simulator allows behavioral responses to adapt to changing
conditions while retaining a shared set of decision rules. A central
objective is to achieve \emph{micro--macro alignment} by integrating
heterogeneous urban data, where microscopic observations inform individual
behavior and macroscopic measurements constrain its collective
consequences. This formulation provides a unified framework for pursuing
predictive accuracy, mechanistic explainability, and generalization
across environments.

To achieve this alignment, we develop a progressive learning framework
that connects microscopic decision-making with macroscopic supervision
across increasingly broad spatial and temporal scales.
The Agent Atomic Decision Model (AADM) first learns a
behavior prior grounded in physical rules and conditioned on a local
abstraction of the environment. The OD Teacher then turns collective
observations into one-step crowd transfer targets between connected
spatial tiles. Distilling reachable transfers provides differentiable supervision
for local redistribution. Starting from that policy, Proximal Policy Optimization
(PPO) uses AOI occupancy errors to calibrate collective outcomes over
longer, jointly executed rollouts.

The shared \textbf{AADM} learns a behavior prior that maps an abstract
description of an agent's local surroundings
to a probability distribution over atomic decisions. We pretrain this
mapping on simulated actions governed by physical rules and environmental
constraints, giving later training a physically grounded starting point.
This local abstraction supports reuse of the prior across compatible
scenes, tasks, and events.

The \textbf{OD Teacher} learns one-step transfers between connected tiles
by comparing predicted and observed AOI measurements over multiple steps
of population propagation. We adjust these transfer targets for local
reachability and distill them into the \textbf{Social Interaction Residual Network
(SIRN)}. SIRN refines the AADM prior by matching the expected flows implied
by its action probabilities to the adjusted targets. This intermediate
stage translates aggregate observations into differentiable supervision
for local decisions.

Starting from the distilled policy, \textbf{PPO} refines SIRN using
macroscopic measurement errors over jointly executed rollouts. The
\textbf{simulation executor} resolves competition for
shared space and facilities, which can change the transfers that actually
occur. PPO uses rewards derived from these errors along
the simulation trajectory, so updates account for the collective consequences of
realized actions over time. Flow distillation initializes PPO with a
policy trained to match reachable local transfers. In
Section~\ref{exp:sec:ablation}, including this stage improves AOI
occupancy forecasts relative to starting PPO directly from the AADM
prior.

Neuro-Simulator reframes urban crowd forecasting as learning an
executable model of microscopic decisions whose collective outcomes
are calibrated against macroscopic measurements. This formulation
supports heterogeneous data integration, trustworthy simulation, and
reuse across scenarios and tasks. We make four contributions.
\begin{itemize}
 \item \textbf{A mechanism-level unified framework for heterogeneous data.}
 We achieve \emph{mechanism-level unification} by representing each
 information source according to its role in a common executable
 model of crowd dynamics. Static environmental information constrains
 state transitions, exogenous inputs drive the system, and behavioral
 priors guide microscopic decisions. Microscopic observations inform
 agent states, and macroscopic measurements constrain collective
 outcomes through observation operators applied to the same simulation
 history at the relevant spatial and temporal scales.

 \item \textbf{Staged calibration across spatial and temporal scales.}
 We initialize the policy with a physically grounded behavior prior, then
 distill reachable one-step transfers inferred from AOI measurements into
 the individual policy. This differentiable local supervision provides
 a starting point for refining the policy against macroscopic measurement
 errors over jointly executed rollouts.

 \item \textbf{Generalizes across scenarios and tasks.}
 The learned policy can be reused across compatible maps and arrival
 schedules. A single simulation history supports multiple task-specific
 measurements, such as regional headcounts and boundary flow.

 \item \textbf{Evaluation of forecasting and transfer across map configurations.}
 On a railway-station benchmark, Neuro-Simulator reduces mean absolute
 error for multi-step AOI headcount forecasting by \ExtraTreesReduction{} relative
 to ExtraTrees, the strongest of \NBaselines{} baselines. It uses historical
 counts, scheduled ticket volumes, and track summaries. We examine how error changes with forecast
 horizon, test reuse of the frozen policy after a change in station
 connectivity, and assess individual training stages through component
 ablations.
\end{itemize}

\section{Literature survey}
\label{sec:literature}

A central question in crowd dynamics is how to infer the individual decisions
that generate an observed pattern of collective flow. Aggregation makes this
an inverse problem~\cite{vanzuylen1980,vardi1996}. Many sets of agent trajectories yield the same regional
counts, while a fragment of one trajectory reveals little about how the wider
crowd redistributes. Spatiotemporal and LLM-based forecasters model regularities
in aggregate observations. Rule-based and neural simulators specify or learn
the individual transitions from which those observations arise. We compare the
four paradigms by asking what evidence constrains their predictions and which
parts of each model can carry over when the environment or task changes.

\subsection{Spatiotemporal machine learning}
\label{lit:sec:stml}
In regional forecasting, the state is a vector of measurements at each spatial
node~\cite{stresnet2017,patchtst2023}. Let $X_t$ collect these measurements, $G$ the spatial graph, and
$U_t^{\rm known}$ the covariates available at the forecast origin. A model
maps a history of length $L$ to the next $H$ observations:
\begin{equation}
 (\widehat X_{t+1},\ldots,\widehat X_{t+H})
 =f_\omega(X_{t-L+1:t},G,U_t^{\rm known}).
 \label{lit:eq:aggregate}
\end{equation}
STGCN combines graph convolutions across nodes with temporal convolutions
along each node's history~\cite{stgcn2018}. DCRNN uses directed graph diffusion
and a recurrent encoder--decoder, allowing upstream and downstream measurements
to influence a forecast differently~\cite{dcrnn2018}. Graph WaveNet learns an
adaptive adjacency~\cite{gwn2019}, and AGCRN learns node-specific parameters as
well as spatial dependencies~\cite{agcrn2020}. These developments relax assumptions
about which regions influence one another. Their common training signal is the
error in future node measurements. A learned dependency can improve that
prediction even when it does not correspond to a physical route between nodes.

\subsection{LLM-based forecasting}
\label{lit:sec:llm}
LLM-based forecasters address a different limitation of regional prediction:
learning useful representations when labeled histories in the target setting
are scarce. A schematic forecast is
\begin{equation}
 \widehat X_{t+1:t+H}
 =D_\omega\!\left[
 F_{\rm LM}\big(E_\omega(X_{t-L+1:t}),P_t\big)\right].
 \label{lit:eq:llm}
\end{equation}
The encoder $E_\omega$ represents numerical history in a form the pretrained
backbone $F_{\rm LM}$ can process. Context $P_t$ can supply an instruction or
information about the region, and $D_\omega$ decodes the result into future
measurements. GPT4TS adapts a pretrained language backbone to time-series
tasks~\cite{gpt4ts2023}. Time-LLM maps numerical patches into the embedding
space of a frozen language model~\cite{timellm2024}, while CALF addresses
misalignment between numerical and language representations~\cite{calf2025}.
UrbanGPT combines a spatiotemporal encoder with instruction tuning and evaluates
transfer to unseen regions and cities~\cite{urbangpt2024}. Such transfer concerns
the relationship between observations and forecast targets. Predicting how a
changed passage affects individual movement additionally requires a representation
of who can traverse it and how their subsequent decisions unfold.

\subsection{Traditional rule-based simulation}
\label{lit:sec:rules}
A simulator introduces a mechanism connecting the two scales. Given a local
state $s_{i,t}$, neighbors $\mathcal N_{i,t}$, and scene conditions
$\mathcal E_t$, a behavioral rule proposes an action for agent $i$.
The executor advances the population state $S_t$ under external inputs $B_t$:
\begin{equation}
 a_{i,t}=g_\beta(s_{i,t},\mathcal N_{i,t},\mathcal E_t),\qquad
 S_{t+\Delta t}=\mathcal T_{\mathcal E}
       (S_t,\{a_{i,t}\}_i,B_t).
 \label{lit:eq:rules}
\end{equation}
The social-force model specifies how goals, neighbors, and obstacles affect
motion~\cite{helbing1995,hughes2002,hoogendoorn2004}. Floor-field cellular automata assign local transition
probabilities on a lattice~\cite{burstedde2001,friction2003}. ORCA instead constructs a
feasible velocity set from reciprocal collision-avoidance constraints~\cite{orca2011}.
These choices give different meanings to $g_\beta$, whose parameters can be
calibrated within a prescribed rule family. Regional counts and boundary flows
follow from the resulting paths. This makes it possible to examine the effect
of changing the map while retaining the rules. The accuracy of that inference
depends on whether the rule family captures agents' responses under the
changed conditions.

\subsection{Neural simulation}
\label{lit:sec:neural}
Learned agent models replace parts of the rule with a data-driven
transition~\cite{kothari2021}. Social-LSTM pools neighboring agents' hidden
states~\cite{sociallstm2016}, and social interaction is also modeled by
Social GAN, Social-STGCNN, and AgentFormer~\cite{socialgan2018,socialstgcnn2020,agentformer2021}.
Trajectron++ can incorporate environmental context such as semantic
maps~\cite{trajectron2020}. Neural Social Physics learns components of a
social-force formulation~\cite{nsp2022}, and SPDiff conditions a diffusion model
on agent history and physically informed interactions~\cite{spdiff2024}.
Graph-network simulators use a related principle to roll out learned interactions
among particles~\cite{gns2020}. For a probabilistic policy coupled to an
explicit executor, the relationship between local decisions and a task output is
\begin{equation}
 a_{i,t}\sim\pi_\omega(\cdot\mid s_{i,\leq t},\mathcal N_{i,t},\mathcal E_t),
 \qquad S_{t+\Delta t}=\mathcal T_{\mathcal E}(S_t,\{a_{i,t}\}_i,B_t),
 \qquad \widehat Y^{(\ell)}=\mathcal O_\ell(\mathscr H).
 \label{lit:eq:neural}
\end{equation}
Successive decisions produce the history $\mathscr H$. The measurement operator
$\mathcal O_\ell$ selects the quantity of interest for task $\ell$. This link
also clarifies where supervision enters. SPDiff trains on individual
accelerations across a rollout and evaluates the resulting crowd distributions
with macroscopic metrics~\cite{spdiff2024}. When tracks cover only part of the
population, a systematic error in how often agents cross a boundary can persist
even if motion on the tracked fragments is plausible. Observed occupancy then
provides a training signal for the individual dynamics through their collective
effect. Section~\ref{method:sec:method} uses this relationship to formulate
Neuro-Simulator's macroscopic calibration objective.

\subsection{Comparison of modeling paradigms}
\label{lit:sec:comparison}

Table~\ref{tab:paradigms} compares the four paradigms for modeling crowd flow.
Inference speed depends in part on the level of detail each model predicts.
Forecasters can predict regional measurements directly and process many regions
in parallel on a GPU. Rule-based simulators compute each agent's
trajectory step by step. Their decision rules often involve branching logic,
which can be difficult to parallelize efficiently on a GPU. Neuro-Simulator
can accelerate this step by evaluating a neural decision policy for many
agents at once. Both types of simulator enforce the physical constraints
of the environment as they execute each movement.

Spatiotemporal forecasters typically combine regional time series with
task-specific covariates. LLM-based forecasters encode time series for a
language backbone and can use prompts to supply context. Both use these
representations to predict regional measurements. Rule-based simulators
use maps, external demand, and prescribed behavior rules to simulate
individual movement. Their use of observations for calibration depends
on the chosen rule family and fitting procedure.

Neuro-Simulator uses the broadest range of information sources among the
configurations compared in Table~\ref{tab:paradigms}. Observed trajectory
fragments initialize agent states, maps constrain movement, and scheduled
demand determines when new agents enter. Rule-generated examples supply
a behavioral prior, and regional counts guide policy learning through
the collective outcomes of agent decisions. The model combines these
sources through their distinct roles in the same executable dynamics.

Simulators provide a common foundation for modeling crowd flow across sites
and tasks. Adapting a rule-based simulator to an unseen environment generally
requires configuring the spatial map and local behavior rules. Related tasks
can reuse the resulting trajectories. Neuro-Simulator further reduces the need
for manual adjustment by learning how agents interact with their physical
surroundings under certain abstraction. Forecasters typically require additional data for fine-tuning
when the environment or prediction target changes.

Data collection costs depend on what each paradigm uses for supervision.
Forecasters require regional time series that span the operating conditions
of interest. Even dense sensor coverage cannot shorten the time it takes to
observe those conditions. Rule-based simulation requires relatively little
observational data, but specifying behavior and facility rules demands
substantial expert effort. Neuro-Simulator draws on several types of scene
and movement data and derives macroscopic quantities from individual
trajectories. In a busy site with dense camera or sensor coverage, many
trajectories and regional observations can be collected within a short interval.

\begin{table}[htbp]
\centering\small
\caption{Comparison of four crowd-modeling paradigms. Transfer ratings concern
reuse within compatible environments and related tasks; they do not assert
guaranteed prediction accuracy. Data collection cost is expressed by the
dominant data requirements. Information source diversity is a qualitative
comparison of the configurations described above.}
\label{tab:paradigms}
\setlength{\tabcolsep}{4pt}
\renewcommand{\arraystretch}{1.3}
\begin{tabular}{@{}>{\raggedright\arraybackslash}p{43mm}*{4}{>{\centering\arraybackslash}p{25mm}}@{}}
\toprule
Comparison dimension & Spatiotemporal ML & LLM-based forecasting & Traditional rule-based simulator & Neuro-Simulator\\
\midrule
Inference speed & Fast & Fast & Slow & Medium\\
Ability to learn from data & True & True & False & True\\
Diversity of information sources & Moderate & Moderate & Broad & Broadest\\
Information use & Feature-based & Feature-based & Rule-driven &
Role-specific integration\\
Enforcement of physical constraints & False & False & True & True\\
Generalization to a new environment & Hard & Medium & Medium & Easy \\
Generalization to a related task & Hard & Hard & Easy & Easy\\
Data collection cost & Long observation period & Long observation period & Domain expertise & Rich scene data\\
\bottomrule
\end{tabular}
\end{table}

\section{Problem formulation and simulation interface}
\label{problem:sec:formulation}

The problem is to learn how agents move in a shared environment when their
trajectories are only partially observed. We model how individual decisions
generate regional counts through a common population process. A rule-based
simulator supplies labeled examples of individual decisions, and measured
regional counts constrain the collective consequences of the learned policy.

\subsection{A rule-based simulator for pretraining}
\label{problem:sec:pretraining-simulator}
A rule-based simulator consists of an environment, simulated agents with
prescribed behavior rules, and a state transition operator. The environment
$\mathcal E$ defines where agents can move. At time $t$, the scene
$S_t^R$ contains the active agents $\mathcal A_t$ and the state of the
facilities. For each agent $i$, a rule $\pi_R$ proposes an action from
the information $z_{i,t}^R$ available to that agent. The transition
operator applies the proposals subject to the constraints of the environment
and advances the scene:
\begin{equation}
 a^R_{i,t}\sim\pi_R(\cdot\mid z^R_{i,t}),\qquad
 S^R_{t+\Delta t}=\mathcal T_{\mathcal E}
       (S^R_t,\{a^R_{i,t}\}_{i\in\mathcal A_t},B_t).
 \label{problem:eq:rule-transition}
\end{equation}
The external input $B_t=(\mathcal I_t,u_t)$ supplies the scheduled entries
$\mathcal I_t$ and externally specified facility conditions $u_t$ for the
transition. A \emph{scheduled arrival} is the entry of one simulated agent
into the modeled space at the specified time. Each simulated agent contributes one to the headcount while active.
An agent completes a trip upon reaching an eligible destination.

Iterating these transitions yields the simulation history $\mathscr H^R$.
From this history, we extract examples for pretraining AADM:
\begin{equation}
 \mathscr H^R\ \longmapsto\
 \mathcal D_\mu=\{(z^R_{i,t},q^*_{i,t},\Delta c^*_{i,t},d_i)\}_{i,t}.
 \label{problem:eq:rule-dataset}
\end{equation}
Each example pairs the agent's information before the decision with its
realized action class $q^*_{i,t}$, displacement $\Delta c^*_{i,t}$ for a
walking action, and assigned destination $d_i$.

\subsection{Components of Neuro-Simulator}
\label{problem:sec:interface}
\label{method:sec:data}
\paragraph{Microscopic module: learning from simulated decisions.}
Each sample $(z^R,q^*,\Delta c^*,d)$ in $\mathcal D_\mu$ pairs an agent's
pre-decision information with the action taken by the rule-based simulator.
Given $z^R$, AADM predicts a distribution over MOVE, WAIT, UP, DOWN, and EXIT.
For MOVE it also predicts a conditional distribution over displacements.
Let $\mathcal B_q$ contain the samples of class $q$ in a training batch and
$\mathcal Q_+$ the classes present. With $\langle\cdot\rangle_{\mathcal B}$
denoting a sample mean, the pretraining objective is
\[
\begin{aligned}
 \theta^\star &= \arg\min_\theta\,\mathcal L_\mu(\theta;\mathcal D_\mu),\\
 \mathcal L_\mu &=
 \frac{1}{|\mathcal Q_+|}\sum_{q\in\mathcal Q_+}
 \big\langle-\log p_\theta(q^*\mid z^R)\big\rangle_{\mathcal B_q}
 +\big\langle-\log p_\theta(\Delta c^*\mid \mathrm{MOVE},z^R)
    \big\rangle_{\mathcal B_{\rm MOVE}}+\mathcal L_{\rm aux}.
\end{aligned}
\]
Averaging within each action class gives rare actions an explicit training
signal. The displacement term is omitted in a batch without MOVE samples.
The auxiliary loss supervises movement magnitude, direction, and the assigned
destination $d$ as specified in Equation~\eqref{method:eq:stage1-loss}.
The fitted distribution $p_{\theta^\star}$ is the individual behavior prior.

\paragraph{From individual decisions to collective motion.}
With AADM frozen, SIRN uses the agent's neighbors to adjust its action
scores. The resulting policy $\pi_{\theta^\star,\psi}$ proposes actions,
and the executor advances the population from its initialized scene:
\begin{equation}
 a_{i,t}\sim\pi_{\theta^\star,\psi}(\cdot\mid z_{i,t}),\qquad
 S_{t+\Delta t}=\mathcal T_{\mathcal E}
       (S_t,\{a_{i,t}\}_{i\in\mathcal A_t},B_t).
 \label{method:eq:hard-transition}
\end{equation}
Short observed trajectory fragments inform the positions and recent
motion of agents in the initial scene $S_0$. Successive states and executed
events form the simulation history
$\mathscr H_{0:K}$. The policy determines what agents propose, and the
executor determines what takes effect. An EXIT proposal removes the agent only when the executor accepts the departure.

\paragraph{Macroscopic supervision.}
\label{problem:sec:training}
Let $\mathrm{AOI}_z$ denote the set of positions in region $z$, including floor
identity. For a rollout initialized at origin $o$, the forecast for region
$z$ at time $t$ is its simulated headcount:
\begin{equation}
 \widehat y_{o,z,t}=N_z(t)
 =\sum_{i\in\mathcal A_t}\Ind[s_{i,t}\in\mathrm{AOI}_z].
 \label{method:eq:aoi-observer}
\end{equation}
Each active agent in the region contributes one. The corresponding visual
count $y_{o,z,t}$ supplies a target when the observation is valid. Let
$\mathcal D_M$ contain these observed region--time pairs. Writing $\Theta$
for the trainable parameters of the framework and $\theta$ for the AADM
parameters, the two scales supply complementary learning objectives.
\begin{equation}
 \mathcal L_\mu(\theta;\mathcal D_\mu),
 \qquad
 \mathcal L_M(\Theta;\mathcal D_M).
 \label{problem:eq:unified-observation-goal}
\end{equation}
The microscopic objective fits AADM using simulated action labels. The
macroscopic objective compares predicted counts in
Equation~\eqref{method:eq:aoi-observer} with the corresponding measurements.
After AADM pretraining, the OD Teacher and SIRN use macroscopic supervision
in the stages described in Section~\ref{method:sec:method}.

\subsection{Downstream quantities from a simulation rollout}
\label{problem:sec:observation}
A rollout $\mathscr H_{0:K}$ records where each agent is and which events
occur. Each task applies a measurement $\mathcal O_\ell$ to this history,
$\widehat Y^{(\ell)}=\mathcal O_\ell(\mathscr H_{0:K})$. Below, $I=(a,b]$ is
the reporting interval and time is measured in seconds. Ratios are defined
only for positive denominators.

\paragraph{Regional density and congestion.}
Let $N_z(t)$ be the headcount from Equation~\eqref{method:eq:aoi-observer},
$A_z$ the region's area in square metres, and $\overline N_z$ its occupancy limit.
\begin{equation}
 \rho_z(t)=\frac{N_z(t)}{A_z},\qquad
 T_z(I)=\int_a^b\Ind[N_z(t)>\overline N_z]\,dt,\qquad
 X_z(I)=\int_a^b [N_z(t)-\overline N_z]_+\,dt .
 \label{problem:eq:congestion}
\end{equation}
Density $\rho_z$ gives agents per square metre at one instant. Computing it
cell by cell yields a density map. $T_z$ counts seconds above the limit.
$X_z$ accumulates excess occupancy above the limit over those seconds,
in person-seconds, with $[x]_+=\max(x,0)$.

\paragraph{Boundary flow and walking speed.}
For adjacent regions $u$ and $v$, let $c_{i,uv}(I)$ count agent $i$'s
recorded crossings from $u$ to $v$ during $I$. The directed flow count and
its mean rate are
\begin{equation}
 F_{uv}(I)=\sum_i c_{i,uv}(I),\qquad
 q_{uv}(I)=\frac{F_{uv}(I)}{b-a}.
 \label{problem:eq:boundary-flow}
\end{equation}
Each crossing contributes one, including a repeat crossing by the same agent.
Dividing by the interval length gives crossings per second. To measure walking
speed, take the agents $\mathcal W_z(t_k)$ walking in $z$ at the start
of step $k$. Let $L_{i,k}$ be the distance each walks during the step,
in metres, excluding transfers between floors. Their mean speed is
\begin{equation}
 \overline v_z(t_k)=\frac{1}{|\mathcal W_z(t_k)|}
 \sum_{i\in\mathcal W_z(t_k)}\frac{L_{i,k}}{t_{k+1}-t_k}.
 \label{problem:eq:mean-speed}
\end{equation}
Each agent contributes one speed in metres per second.

\paragraph{Trip, dwell, and waiting times.}
Let $\mathcal V$ contain episodes ending in $I$ with both event times recorded.
Subtract the start time from the end time for each episode, then average:
\begin{equation}
 \overline D(\mathcal V)=\frac{1}{|\mathcal V|}
 \sum_{j\in\mathcal V}(\tau_j^{\rm end}-\tau_j^{\rm start}).
 \label{problem:eq:duration}
\end{equation}
The event pair defines the measure. Site entry to departure gives trip time,
regional entry to exit gives dwell time, and queue entry to service start gives
waiting time. Total time spent in $z$ during $I$ is $\int_a^b N_z(t)\,dt$,
which also includes the observed portions of unfinished visits.

\paragraph{Queue length and facility utilization.}
For facility $s$, let $\mathcal Q_s(t)$ be its waiting agents and $G_s$ its
servers. Queue length $Q_s(t)$ and utilization $U_s(I)$ measure demand and
service activity, respectively:
\begin{equation}
 Q_s(t)=\sum_{i\in\mathcal A_t}\Ind[i\in\mathcal Q_s(t)],\qquad
 U_s(I)=\frac{\sum_{g\in G_s}\int_a^b\Ind[g\text{ available and busy at }t]\,dt}
              {\sum_{g\in G_s}\int_a^b\Ind[g\text{ available at }t]\,dt}.
 \label{problem:eq:utilization}
\end{equation}
$Q_s$ counts agents waiting at one instant. Its integral gives total waiting
person-seconds during $I$. $U_s$ divides busy server-seconds by available
server-seconds across the facility.

\paragraph{Plan comparison.}
For each candidate plan $m\in\mathcal P$, run $R$ stochastic rollouts from
the same initial scene under the same external demand. Let $J$ be a prespecified
cost computed from the resulting history, such as total waiting time summed over agents.
\begin{equation}
 m^*\in\arg\min_{m\in\mathcal P}
       \frac{1}{R}\sum_{r=1}^{R}J(\mathscr H^{m,r}).
 \label{problem:eq:task-composition}
\end{equation}
The selected plan has the lowest mean simulated cost across its $R$ runs.

\subsection{Integrating information through the simulation history}
\label{problem:sec:information-integration}
The same simulation history connects sources that enter the dynamics in
different ways. Observed trajectory fragments inform $S_0$, the map and
facility connections in $\mathcal E$ define which transitions are admissible,
and scheduled demand enters through $B_t$. Prescribed behavioral rules
generate the training examples that shape the AADM prior
$p_{\theta^\star}$. The observation operators $\mathcal O_\ell$ align
simulated quantities with measurements at their own spatial and temporal
scales. In this study, AOI counts constrain how the policy redistributes the
population. Together these sources restrict the set of plausible dynamics,
while multiple patterns of individual behavior can remain consistent with
the available observations.

\subsection{Forecast evaluated in this study}
\label{problem:sec:task}
\paragraph{Macroscopic training targets.}
The crowd measures in Section~\ref{problem:sec:observation} can provide
additional supervision when corresponding field measurements are available.
Let $\mathcal K$ contain the
observed metric types and $\mathcal V_\ell$ the samples with a valid measurement
of type $\ell$. The macroscopic term in
Equation~\eqref{problem:eq:unified-observation-goal} can then take the form
\[
 \mathcal L_M(\Theta)=
 \sum_{\ell\in\mathcal K}\frac{\omega_\ell}{|\mathcal V_\ell|}
 \sum_{j\in\mathcal V_\ell}
 d_\ell\!\left(\mathcal O_{\ell,j}(\mathscr H_\Theta),y_j^{(\ell)}\right).
\]
For each sample $j$, the measurement operator selects the same location and
time span in the rollout as in the observation $y_j^{(\ell)}$.
The loss $d_\ell$ accounts for the metric's scale, and $\omega_\ell$ sets its
contribution. Reliable, complementary targets can improve learning by
distinguishing behaviors that fit the same headcounts. For example, unchanged
occupancy is consistent with both little movement and large, balanced flows
in opposite directions. Directional crossing counts distinguish these cases.
At the study site, the available sensors provide aligned AOI headcounts but
lack independent measurements of the other outcomes. We therefore use AOI
occupancy as the sole macroscopic training target.

\paragraph{AOI forecasting protocol.}
At origin $t_0$, Neuro-Simulator uses the map, a scene initialized from
pre-origin observations, and the schedule known at $t_0$, including scheduled
future arrivals. A single closed-loop rollout uses
five-second decisions to predict instantaneous AOI counts at six endpoints:
\begin{equation}
 \widehat{\mathbf Y}_{t_0}
 =\big(\widehat y_{t_0,z,t_0+300h\,{\rm s}}\big)_{z\in\mathcal Z,\ h=1,\ldots,6}.
 \label{problem:eq:task}
\end{equation}
The six forecasts share one initialization and receive no intervening observed
counts or coordinates. The retrospective evaluation assesses occupancy at
5--30 minutes. Individual paths, facility outcomes, and responses to changed
conditions each require separate validation.

\section{Methodology}
\label{method:sec:method}

Throughout this section, we use AOI occupancy (the headcount in each
area of interest at a given time) to illustrate how macroscopic
measurements guide the training of individual decision policies.
The training stages implement the information interfaces in
Section~\ref{problem:sec:information-integration}. Observed trajectory
fragments initialize agents already in the scene, scheduled demand
specifies future entries, and the map constrains movement.

For the joint execution in Equation~\eqref{method:eq:hard-transition},
the macroscopic calibration goal is
\[
 \pi^\star\in\arg\min_\pi\,
 \mathbb E_{\mathscr H_\pi}\!\left[
 \sum_{\ell\in\mathcal K}\omega_\ell\,
 d_\ell\!\left(\mathcal O_\ell(\mathscr H_\pi),Y^{(\ell)}\right)
 \right].
\]
Here $\mathscr H_\pi$ is the executed history under the agent policy $\pi$.
For each available measurement type $\ell\in\mathcal K$,
$\mathcal O_\ell$ extracts the simulated counterpart of $Y^{(\ell)}$.
The discrepancy $d_\ell$ and weight $\omega_\ell$ have the roles defined
in Section~\ref{problem:sec:task}.

We pretrain the Agent Atomic Decision Model (AADM) on labeled trajectories
from the rule-based simulator. All agents share this decision model.
It learns which actions are plausible under the scene's physical constraints,
which the simulator enforces when executing the sampled actions.

We then freeze AADM and train the origin--destination (OD) Teacher to infer
flows between neighboring tiles. Subdividing the scene into tiles represents
a journey between AOIs as a sequence of local transfers. We calibrate the
Teacher's transfer targets to local reachability and distill them into
the Social Interaction Residual Network (SIRN), which learns corrections
to AADM's action scores. The resulting policy proposes the
individual actions used in Equation~\eqref{method:eq:hard-transition}.

\begin{figure}[p]
\centering
{\small\textbf{(a) AADM pretraining and probabilistic prediction}}\par
\includegraphics[page=1,width=\linewidth,trim={30bp 55bp 20bp 110bp},clip]{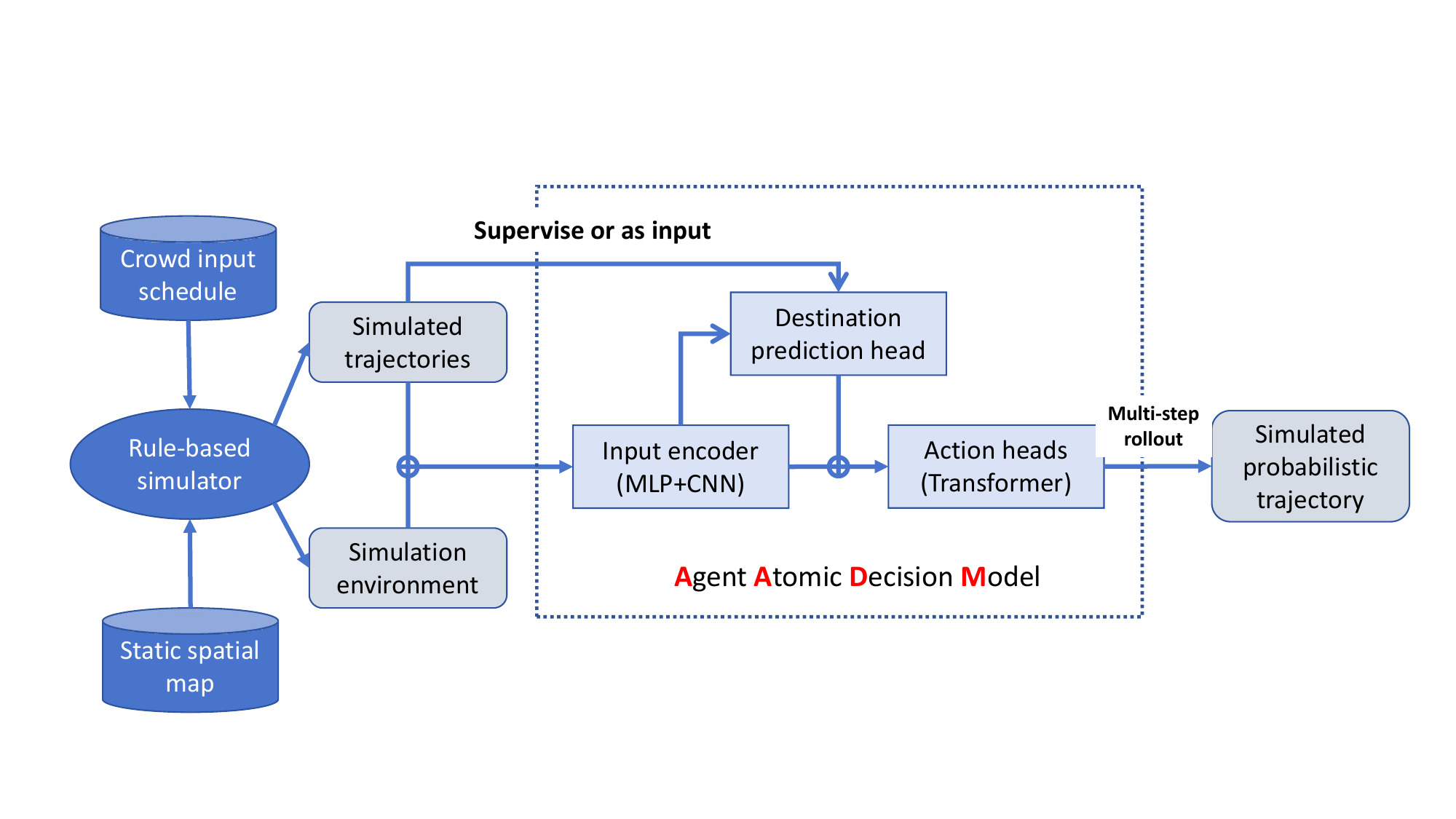}
\par\vspace{1ex}
{\small\textbf{(b) OD Teacher supervision and SIRN refinement}}\par
\includegraphics[page=2,width=\linewidth,trim={0bp 20bp 0bp 10bp},clip]{figures/framework.pdf}
\caption{(a) AADM learns individual decisions from trajectories generated under
a schedule of agent arrivals. (b) The OD Teacher infers transfers from
instantaneous AOI headcounts (labeled \emph{AOI density data}). Reachability
calibration caps each transfer target at the number of agents who could
make that crossing in one step. SIRN learns from these targets, and PPO refines
its policy using the AOI counts produced during rollout.}
\label{method:fig:framework}
\end{figure}

In the final stage, Proximal Policy Optimization (PPO) refines SIRN using AOI
occupancy errors along simulated trajectories. It uses each
agent's contribution to the change in AOI count error during rollout as a
reward for updating SIRN. This lets the collective outcome guide individual
decisions even when discrete movements preclude backpropagation through the
simulation. Figure~\ref{method:fig:framework} summarizes the process.

\FloatBarrier

\subsection{Rule-based simulator: trajectory generation and execution}
\label{method:sec:rule-simulator}

The rule-based simulator generates labeled agent trajectories for a given
scene and its time-dependent origin--destination demand. The scene map defines
where agents can move. Behavioral rules determine how they approach their
destinations and respond to nearby agents. Executing these decisions under
the scene's constraints supplies the examples used to pretrain AADM.

\paragraph{Step 1: initialize the scene from origin--destination demand.}
The simulator uses the scene map and the origin--destination demand schedule
to assign each arriving agent an entry time, origin, and destination.
Observed tracks, when available, initialize agents already in the scene.

\paragraph{Step 2: build destination and crowd fields.}
The inputs are walkable space, obstacles, destinations, and the current population.
For destination $d$, propagate a nonnegative path cost on the map graph~\cite{dijkstra1959}:
\begin{equation}
 L_d(c)=1+\min_{\pi:c\leadsto d}\sum_{e\in\pi}\ell(e),\qquad
 U_d^0(c)=1-\exp\!\left[-\frac{(L_d(c)-1)^2}{2s_U^2}\right]
 \quad\text{on ordinary reachable cells}.
 \label{method:eq:rule-sim-static}
\end{equation}
Each edge joins adjacent walkable cells, and $\ell(e)$ is its traversal cost.
The parameter $s_U$ sets the spatial scale of the potential. Unreachable cells
have infinite potential. Reaching the assigned destination completes the trip.

\begin{equation}
\begin{aligned}
 \rho_\tau(c)&=\sum_{i\in\mathcal A_\tau}\Ind[c_i=c],\\
 U_{d,\tau}(c)&=U_d^0(c)+\sum_x\rho_\tau(x)K(c-x),\\
 K(a,b)&=\left[A\exp\!\left(-\frac{a^2}{2\sigma_x^2}\right)\right]
          \left[A\exp\!\left(-\frac{b^2}{2\sigma_y^2}\right)\right].
\end{aligned}
\label{method:eq:rule-sim-fields}
\end{equation}
Equation~\eqref{method:eq:rule-sim-fields} turns the current agent
distribution into a potential that discourages collision. The $\rho_\tau(c)$ is the number of agents at
cell $c$ at time $\tau$. 
The $U_{d,\tau}(c)$ is the destination potential considering current position $c$ and surrounding crowd. A cell receives a
larger additional potential when nearby cells contain more agents. 
The $K(\cdot)$ is a decay factor to decrease the influence from farther crowds. This potential field ranks candidate positions for each agent, with lower values indicating preferred positions.

\paragraph{Step 3: select the action class.}
Given agent $i$'s current position, assigned destination, and local fields,
the simulator applies destination-completion, floor-transition, and waiting
rules to select an action class $q$ from
$\mathcal Q=\{\mathrm{UP},\mathrm{DOWN},\mathrm{WAIT},\mathrm{EXIT},\mathrm{MOVE}\}$:
\begin{itemize}
 \item \textbf{UP}: take a permitted passage to a higher floor when the route
 to the assigned destination requires an upward floor change.
 \item \textbf{DOWN}: take a permitted passage to a lower floor when the route
 requires a downward floor change. 
 \item \textbf{WAIT}: remain at the current position for this decision interval
 when a waiting rule applies or movement is blocked; the trip remains active.
 \item \textbf{EXIT}: end the trip and remove the agent from the active
 population once the designated departure condition is satisfied.
 \item \textbf{MOVE}: select ordinary walking on the current floor when no
 departure, floor-transition, or waiting rule applies.
\end{itemize}
The output is an action class, rather than a walking displacement. For MOVE,
Steps 4 and 5 determine a feasible walking position; if no moving candidate
is selected, the realized action is WAIT. Other classes are executed directly
under the corresponding scene constraints.

\paragraph{Step 4: filter candidate walking positions.}
Let $r_i$ be the maximum number of grid edges agent $i$ can traverse
in one movement decision. For ordinary walking, the local map, occupancy,
and recent movements determine the candidate cells:
\begin{equation}
\begin{aligned}
 M_{i,\tau}(c)&=\Ind[c\text{ walkable}]
 \Ind[\rho_\tau(c)<\rho_{\max}(c)]
 \Ind[c\notin\mathcal H_i^{(10)}],\\
 \mathcal C_i^{\rm walk}
 &=\{c_i\}\cup
 \{c\ne c_i:\operatorname{dist}_{4,M_{i,\tau}}(c_i,c)\leq r_i\}.
\end{aligned}
 \label{method:eq:rule-sim-candidates}
\end{equation}
The simulator constructs the candidate list using the following rules.
\begin{itemize}
 \item Keep walkable cells and exclude obstacles.
 \item Exclude cells whose occupancy reaches the local limit $\rho_{\max}(c)$.
 \item Exclude up to ten recently visited action destinations, collected in
 $\mathcal H_i^{(10)}$, to discourage repeated backtracking. The current cell
 remains the search origin even when it appears in this history.
 \item Keep cells reachable within $r_i$.
\end{itemize}
The set $\mathcal C_i^{\rm walk}$ includes the current position $c_i$ as
the option to wait. Its cardinality $|\mathcal C_i^{\rm walk}|$ is the number
of distinct candidate positions.

\paragraph{Step 5: select the next walking position.}

The simulator also includes a \emph{random-walk preselection}. Order the
moving candidates by increasing potential and place the wait option last.
With exploration probability $\varepsilon_i$, sample an index from this list:
\begin{equation}
 J_i=\begin{cases}
 0,&\text{with probability }1-\varepsilon_i,\\
 \operatorname{Uniform}\{0,\ldots,|\mathcal C_i^{\rm walk}|-1\},
   &\text{with probability }\varepsilon_i.
 \end{cases}
 \label{method:eq:rule-sim-preselection}
\end{equation}
The second permits exploration among the filtered candidates. The first branch proposes the lowest-potential position. In the current walking routine, the subsequent local-flow scorer scans the ordered list and can replace this
proposal, so $\varepsilon_i$ specifies the preselection probability.

For candidate $c_k$, let $\mathsf V_{iq}$ contain the $N_{iq}$ local velocity
entries in its displacement quadrant. The main walking preference combines
a local-flow score with the candidate's rank in the potential ordering:
\begin{equation}
\begin{aligned}
 a_i(c_k)&=\frac{1}{2N_{iq}}\sum_{\nu\in\mathsf V_{iq}}
 \left(\Ind[\nu_x c_{k,x}^{\rm loc}>0]+
       \Ind[\nu_y c_{k,y}^{\rm loc}>0]\right),\\
 s_i(c_k)&=a_i(c_k)\left(1-\frac{\operatorname{rank}_i(U_{d,\tau}(c_k))}{|\mathcal C_i^{\rm walk}|}\right).
\end{aligned}
\label{method:eq:rule-sim-score}
\end{equation}
Here $a_i(c_k)\in[0,1]$ expresses a preference based on the nearby velocity
field. Its behavioral motivation is to favor movement compatible with the
surrounding flow.
Here $\operatorname{rank}_i(U_{d,\tau}(c_k))$ is the candidate's zero-based
position in the ascending ordered list. The length of the list is $|\mathcal C_i^{\rm walk}|$ as mentioned in eq. \ref{method:eq:rule-sim-preselection}.  The score $s_i$ therefore combines local flow preference with a preference for low-potential walking positions and the agent selects the candidate with the highest $s_i$. If  $|\mathcal C_i^{\rm walk}| =0 $, the agent stays. 

\begin{algorithm}[htbp]
\caption{Agent trajectory generation with the rule-based simulator}
\label{method:alg:rule-sim}
\begin{algorithmic}[1]
\Require Scene map, origin--destination demand schedule, initial agents
\State Build destination potentials and initialize occupancy and velocity fields
\For{each simulation time step $\tau$}
 \State Add scheduled agents at their assigned origins
 \For{each batch $\mathcal B$}
  \For{each agent $i\in\mathcal B$}
   \State Gather the agent's history and local fields
   \State Select action class $q$ using the rules in Step 3
   \If{$q=\mathrm{MOVE}$}
    \State Filter reachable walking positions by \eqref{method:eq:rule-sim-candidates}
    \State Order candidates by destination potential
    \State Select a walking position using \eqref{method:eq:rule-sim-score}
    \State Clip movement to a traversable path; use WAIT if blocked
   \Else
    \State Execute $q$ under the scene's floor-transition, waiting, or departure rules
   \EndIf
   \State Record the decision context and realized action
  \EndFor
 \EndFor
 \State End trips whose destinations have been reached
\EndFor
\State Export recorded histories as pretraining examples and retain unfinished trips
\end{algorithmic}
\end{algorithm}
\FloatBarrier

\subsection{AADM: a factorized probabilistic behavior prior}
\label{method:sec:stage1}

\begin{figure}[htbp]
\centering
\includegraphics[width=0.98\linewidth]{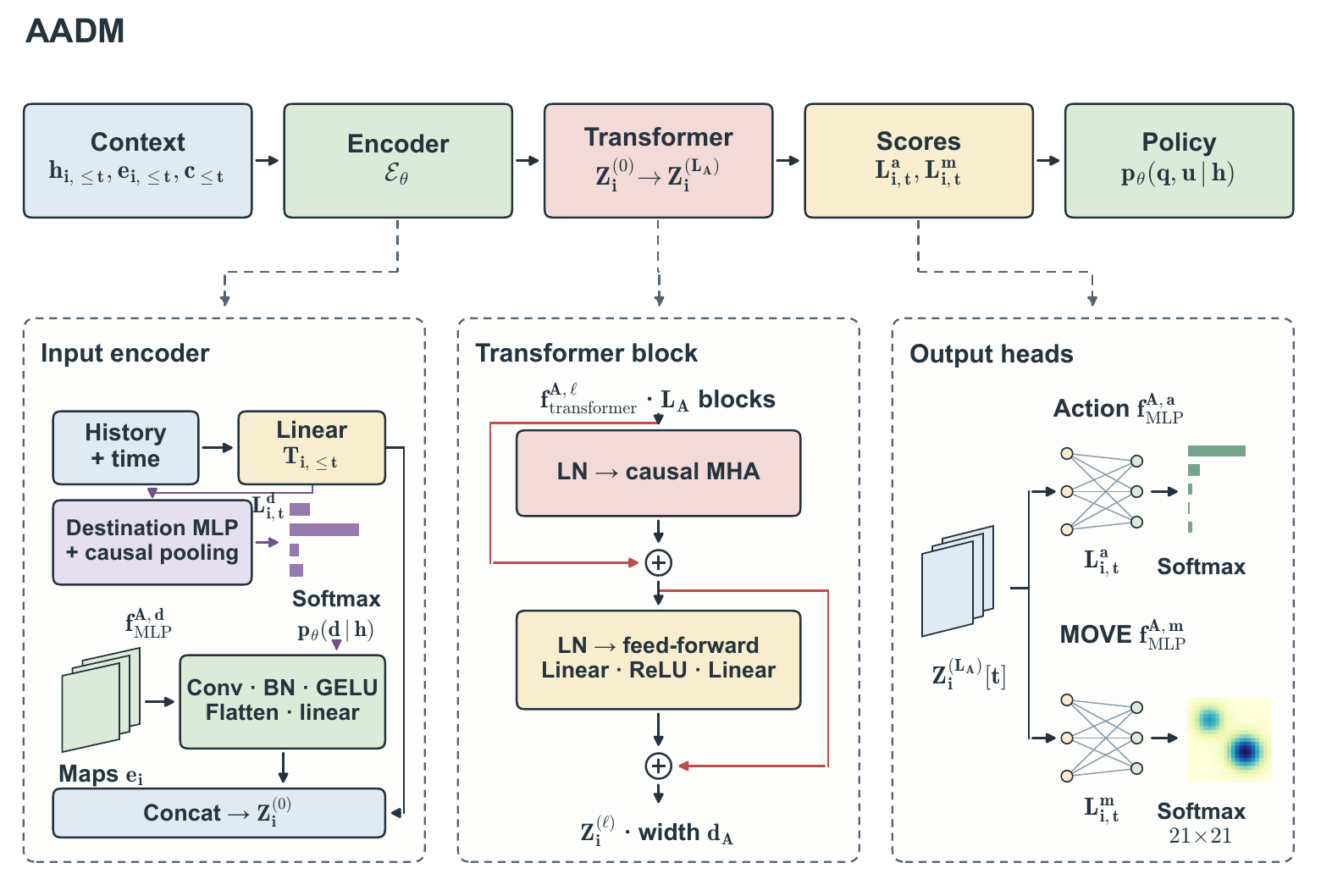}
\caption{AADM architecture, with tokens and score tensors defined in Equations~\eqref{method:eq:aadm-encoder}--\eqref{method:eq:aadm}. Destination scores $L^d_{i,t}$ pass through softmax to condition local maps. Action and MOVE scores are decoded by Equation~\eqref{method:eq:aadm-policy}. Probability bars and the MOVE heatmap are illustrative; the destination count is scene-dependent.}
\label{method:fig:aadm-architecture}
\end{figure}

AADM learns a shared individual decision rule from the simulator dataset
$\mathcal D_\mu$. Its parameters $\theta$ convert each agent's observed
context into action probabilities. This transfers the simulator's movement
rules into a reusable neural prior; physical constraints are subsequently
enforced when the simulator executes the proposed actions.
Figure~\ref{method:fig:aadm-architecture} shows the network.

\paragraph{Step 1: encode the available history and predict decision scores.}
For agent $i$ at current time $t$, the inputs contain the following
information from Section~\ref{method:sec:rule-simulator}. For a historical
timestamp $\tau\leq t$, write $c_i(\tau)$ for agent $i$'s position
$c_i$ at that time; the prefix $\leq t$ excludes future observations.
\begin{itemize}
 \item $h_{i,\leq t}$ is the trajectory prefix containing the normalized
 position sequence $\{c_i(\tau):\tau\leq t\}$. These are the agent
 locations used by the simulator; their temporal order describes past motion.
 \item $e_{i,\leq t}$ contains local patches of the occupancy field
 $\rho_\tau(c)$, velocity entries $\nu=(\nu_x,\nu_y)$ from the local sets
 $\mathsf V_{iq}$, and destination-potential fields $U_d^0(c)$ for the
 candidate destinations $d$. These quantities are defined in
 Equations~\eqref{method:eq:rule-sim-static},
 \eqref{method:eq:rule-sim-fields}, and~\eqref{method:eq:rule-sim-score}.
 Patches are centered at $c_i(\tau)$; the cell offsets $c-c_i(\tau)$ use
 the same local-coordinate convention as $c_k^{\rm loc}$ in the walking
 score. Thus the environment input describes nearby crowding, flow, and
 destination guidance in the agent's spatial context.
 \item $c_{\leq t}$ contains periodic clock features computed from the
 historical timestamps $\{\tau:\tau\leq t\}$, using the simulation time
 $\tau$ introduced in Section~\ref{method:sec:rule-simulator}.
 Here $c_{\leq t}$ denotes temporal context, whereas $c$ in the spatial
 fields denotes a map cell.
\end{itemize}

The input encoder $\mathcal E_\theta$ combines separate feature projections
$f_{\mathrm{MLP}}^{A,\mathrm{input}}$ with the local-map encoder
$f_{\mathrm{CNN}}^{A,\mathrm{map}}$:
\begin{equation}
\begin{aligned}
 Z_i^{(0)}&=\mathcal E_\theta(h_{i,\leq t},e_{i,\leq t},c_{\leq t}),\\
 Z_i^{(\ell)}&=f_{\mathrm{transformer}}^{A,\ell}
 \big(Z_i^{(\ell-1)};M_i\big),\qquad \ell=1,\ldots,L_A.
\end{aligned}
\label{method:eq:aadm-encoder}
\end{equation}

$Z_i^{(0)}$ is the encoded input sequence, and $Z_i^{(\ell)}$ is its
representation after Transformer block $\ell$~\cite{vaswani2017}. There are $L_A$ blocks, each
preserving token width $d_A$. The mask $M_i$ prevents attention to future or
padded observations, so training uses the same information available during
rollout. Each $f_{\mathrm{transformer}}^{A,\ell}$ contains layer normalization,
causal multi-head self-attention, and a feedforward network, with a residual
connection around each sublayer and activated by ReLU function. These blocks combine past observations to distinguish transient motion from
persistent behavioral intent.

\begin{equation}
\begin{aligned}
 L^a_{i,t}&=f_{\mathrm{MLP}}^{A,a}\big(Z_i^{(L_A)}[t]\big),\\
 L^m_{i,t}&=\operatorname{reshape}_{(2r_{i}+1) \times (2r_{i}+1)}
 \!\left(f_{\mathrm{MLP}}^{A,m}\big(Z_i^{(L_A)}[t]\big)\right),\\
 L^d_{i,t}&=\operatorname{Pool}_{\leq t}
 \!\left(f_{\mathrm{MLP}}^{A,d}(T_{i,\leq t})\right).
\end{aligned}
\label{method:eq:aadm}
\end{equation}

The first two lines map the final token $Z_i^{(L_A)}[t]$ to action logits
$L^a_{i,t}\in\mathbb R^5$ and movement logits
$L^m_{i,t}\in\mathbb R^{ (2r_{i}+1)\times  (2r_{i}+1)}$, where $r_{i}$ denotes the maximum movement speed per simulation step as introduced in eq.\ref{method:eq:rule-sim-candidates} \footnote{$r_{i} = 10$ per 5 seconds in the experiment setting. The assumed maximum agent speed is 2~m/s. }.  

$L^d_{i,t}\in\mathbb R^D$ denotes the destination scores,
where $D$ is the number of scene destinations. Its input $T_{i,\leq t}$
contains trajectory and time embeddings before local-map encoding.
It use a set of MLP layers to accumulates evidence about the trip destination without using
future motion. With $h$ abbreviating the complete available context,
$p_\theta(d\mid h)=\softmax(L^d)_d$ gives the destination belief.
This belief combines destination-specific attraction fields before the map
CNN is evaluated. Thus destination inference conditions the input features;
it is not a third head attached to the final Transformer token.

The assigned destination $d_i^\star$ supplies a separate label for the
destination branch. For the set $\mathcal I$ of valid agent--time
pairs, its negative log-likelihood is
\begin{equation}
 \mathcal L_{\rm dest}
 =-\frac{1}{|\mathcal I|}\sum_{(i,t)\in\mathcal I}
   \log p_\theta(d_i^\star\mid h_{i,\leq t}).
 \label{method:eq:stage1-dest}
\end{equation}
This loss trains the destination belief from the observed prefix, so that
the attraction fields supplied to the map encoder reflect the assigned trip
intent without using future motion.

\paragraph{Step 2: turn scores into a stochastic action.}
Using the action set $\mathcal Q$ defined in Section~\ref{method:sec:rule-simulator},
let $q$ denote the action class and $u=(u_x,u_y)$ its grid displacement,
used only for MOVE.
Given $L^a$ and $L^m$, decode

\begin{equation}
 \begin{split}
 p_\theta(q\mid h)&=\softmax(L^a)_q,\\
 p_\theta(u\mid q=\mathrm{MOVE},h)
 &=\softmax_{\mathcal U}(L^m)_u,\quad
 \mathcal U=\{-r_{i},\ldots,r_{i}\}^2,\\
 p_\theta(q,u\mid h)
 &=p_\theta(q\mid h)
   p_\theta(u\mid q=\mathrm{MOVE},h)^{\Ind[q=\mathrm{MOVE}]}.
 \end{split}
 \label{method:eq:aadm-policy}
\end{equation}

$p_\theta(q\mid h)$ denotes the probability of each action class; $p_\theta(u\mid q=\mathrm{MOVE},h)$ is the displacement of the movement, conditional on MOVE is the selected action. The displacement space $\mathcal U=\{-r_{i},\ldots,r_{i}\}^2$ is defined as a grid of offsets centered on the agent's current position. The displacement prediction branch is only activated when action is selected as MOVE.

\paragraph{Step 3: learn action classes with balanced supervision.}
The simulator provides the reference class $q^\star_{i,t}$ for each valid
agent--time pair $(i,t)$. The star denotes a supervision label.
Let $\mathcal I_q$ be the pairs labeled as class $q$ in the current batch,
and $\mathcal Q_{\rm present}$ the classes with at least one such pair:

\begin{equation}
 \mathcal L_{\rm class}
 =\frac{1}{|\mathcal Q_{\rm present}|}
   \sum_{q\in\mathcal Q_{\rm present}}
   \frac{1}{|\mathcal I_q|}
   \sum_{(i,t)\in\mathcal I_q}
   -\log p_\theta(q^\star_{i,t}=q\mid h_{i,\leq t}),
 \label{method:eq:stage1-class}
\end{equation}

$\mathcal L_{\rm class}$ first averages the negative log probability of the
correct label within each class, then averages across present classes.
The cardinality $|\mathcal I_q|$ is that class's sample count;
$|\mathcal Q_{\rm present}|$ is the number of represented classes.
This prevents abundant MOVE and WAIT examples from overwhelming rare floor
changes and departures.

\paragraph{Step 4: learn MOVE positions, movement scale, and direction.}
For the MOVE subset $\mathcal I_{\rm MOVE}$, the simulator supplies the
realized offset $u^\star_{i,t}$. Abbreviate the predicted displacement
probability as $p_{i,t}(u)=p_\theta(u\mid q=\mathrm{MOVE},h_{i,\leq t})$,
where $u\in\mathcal U$ is a candidate grid offset. The position loss is
\begin{equation}
 \mathcal L_{\rm move}
 =-\frac{1}{|\mathcal I_{\rm MOVE}|}
   \sum_{(i,t)\in\mathcal I_{\rm MOVE}}
   \log p_{i,t}(u^\star_{i,t}).
 \label{method:eq:stage1-move}
\end{equation}
This loss increases when the demonstrated position receives little
probability. It does not distinguish how the remaining probability is
distributed over incorrect positions. We therefore also supervise movement
scale and coarse direction, computed from the same displacement distribution
without adding prediction heads.

For movement scale, compute the expected displacement length and compare
it with the demonstrated length:
\begin{equation}
\begin{aligned}
 \hat m_{i,t}&=\sum_{u\in\mathcal U}p_{i,t}(u)\|u\|,\\
 \mathcal L_{\rm speed}
 &=\frac{1}{|\mathcal I_{\rm MOVE}|}
   \sum_{(i,t)\in\mathcal I_{\rm MOVE}}
   \Hub\!\left(\frac{\hat m_{i,t}-\|u^\star_{i,t}\|}{r_{i}}\right).
\end{aligned}
\label{method:eq:stage1-speed}
\end{equation}
Here $\|u\|$ is Euclidean length in grid cells, $\hat m_{i,t}$ is its
predicted expectation, and $r_{i}$ used to normalize both prediction and label.
At a fixed decision interval, matching displacement length also matches
walking speed. Taking the expectation of length, rather than the length
of the mean displacement, avoids interpreting opposing movement modes as
zero speed. For a normalized residual $x$, the unit-threshold Huber loss~\cite{huber1964} is
\[
 \Hub(x)=\begin{cases}x^2/2,&|x|\leq1,\\ |x|-1/2,&|x|>1.\end{cases}
\]
It penalizes small errors quadratically and reduces sensitivity to large
residuals compared with squared error.

For direction, divide nonzero offsets into eight angular sectors centered
on directions spaced $\pi/4$ apart. Let $\kappa(u)$ be the sector index
and $P_{i,t}(s)$ the predicted probability of sector $s$, conditional on
nonzero displacement:
\begin{equation}
\begin{aligned}
 \kappa(u)&=\operatorname{round}\!\left(
   \frac{\operatorname{atan2}(u_y,u_x)}{\pi/4}\right)\bmod 8,
   \qquad u\ne\mathbf0,\\
 P_{i,t}(s)&=
 \frac{\sum_{u\in\mathcal U\setminus\{\mathbf0\}}
        p_{i,t}(u)\Ind[\kappa(u)=s]}
      {\max\!\left(\sum_{u\in\mathcal U\setminus\{\mathbf0\}}
        p_{i,t}(u),\epsilon\right)},\\
 \mathcal L_{\rm sector}&=
 -\frac{1}{|\mathcal I_{\rm MOVE}^{+}|}
  \sum_{(i,t)\in\mathcal I_{\rm MOVE}^{+}}
  \log\max\!\left(P_{i,t}(\kappa(u^\star_{i,t})),\epsilon\right).
\end{aligned}
\label{method:eq:stage1-sector}
\end{equation}
The components $u_x,u_y$ specify the horizontal offset;
$\operatorname{atan2}$ gives its angle, and rounding selects the nearest
of the eight directions indexed by $s\in\{0,\ldots,7\}$.
The indicator collects probability from every position in that sector.
The set $\mathcal I_{\rm MOVE}^{+}$ contains MOVE labels with
$\|u^\star_{i,t}\|>0$, and $\epsilon>0$ is a numerical floor.
Zero displacement is excluded because it has no direction. This loss
encourages the correct broad direction even when probability is spread
across different distances within it. Together, the three losses supervise
the demonstrated position, movement scale, and direction. Each average
uses only its valid subset and contributes zero when that subset is empty.

\paragraph{Step 5: combine the training objectives.}
Combine the destination supervision in Step 1, the action-class loss in
Step 3, and the three movement losses in Step 4:
\begin{equation}
 \mathcal L_1=
 \mathcal L_{\rm class}+\mathcal L_{\rm move}
 +0.25(\mathcal L_{\rm speed}+\mathcal L_{\rm sector})
 +0.25\mathcal L_{\rm dest}.
 \label{method:eq:stage1-loss}
\end{equation}
The coefficients 0.25 set the auxiliary terms' relative contributions.
Legal-action masks restrict which actions can be sampled. Among admissible
moves, AADM learns how to use destination potentials and local crowd
conditions to guide progress toward a likely destination. For example,
both directions along a corridor may be legal even when only one leads
toward the intended exit.
Only $\theta$ is optimized. After pretraining, AADM is frozen to preserve
the simulator-derived prior while subsequent stages learn from aggregate
real observations.
Algorithm~\ref{method:alg:stage1} summarizes the procedure.

\begin{algorithm}[htbp]
\caption{Simulator pretraining of the AADM}
\label{method:alg:stage1}
\begin{algorithmic}[1]
\Require Indexed simulator histories and labels; fixed map and destination fields
\For{each mini-batch of agent trajectory prefixes}
 \State Build trajectory, time, local-patch, and connector inputs
 \State Encode tokens with stacked $f_{\mathrm{transformer}}$ blocks
 \State Compute $(L^a,L^m,L^d)$ with the corresponding $f_{\mathrm{MLP}}$ heads
 \State Compute destination loss $\mathcal L_{\rm dest}$ using \eqref{method:eq:stage1-dest}
 \State Compute class-balanced $\mathcal L_{\rm class}$ using all five labels
 \State For MOVE tokens compute $\mathcal L_{\rm move}$, radial-speed Huber loss,
        and eight-sector direction NLL
 \State Combine the losses into $\mathcal L_1$ using \eqref{method:eq:stage1-loss}
 \State Update $\theta$; do not supervise connector identity
\EndFor
\State \Return frozen AADM checkpoint and unchanged input signature
\end{algorithmic}
\end{algorithm}
\FloatBarrier

\FloatBarrier

\subsection{OD Teacher: infer coarse transfers from aggregate counts}
\label{method:sec:teacher}

\begin{figure}[htbp]
\centering
\includegraphics[width=0.98\linewidth]{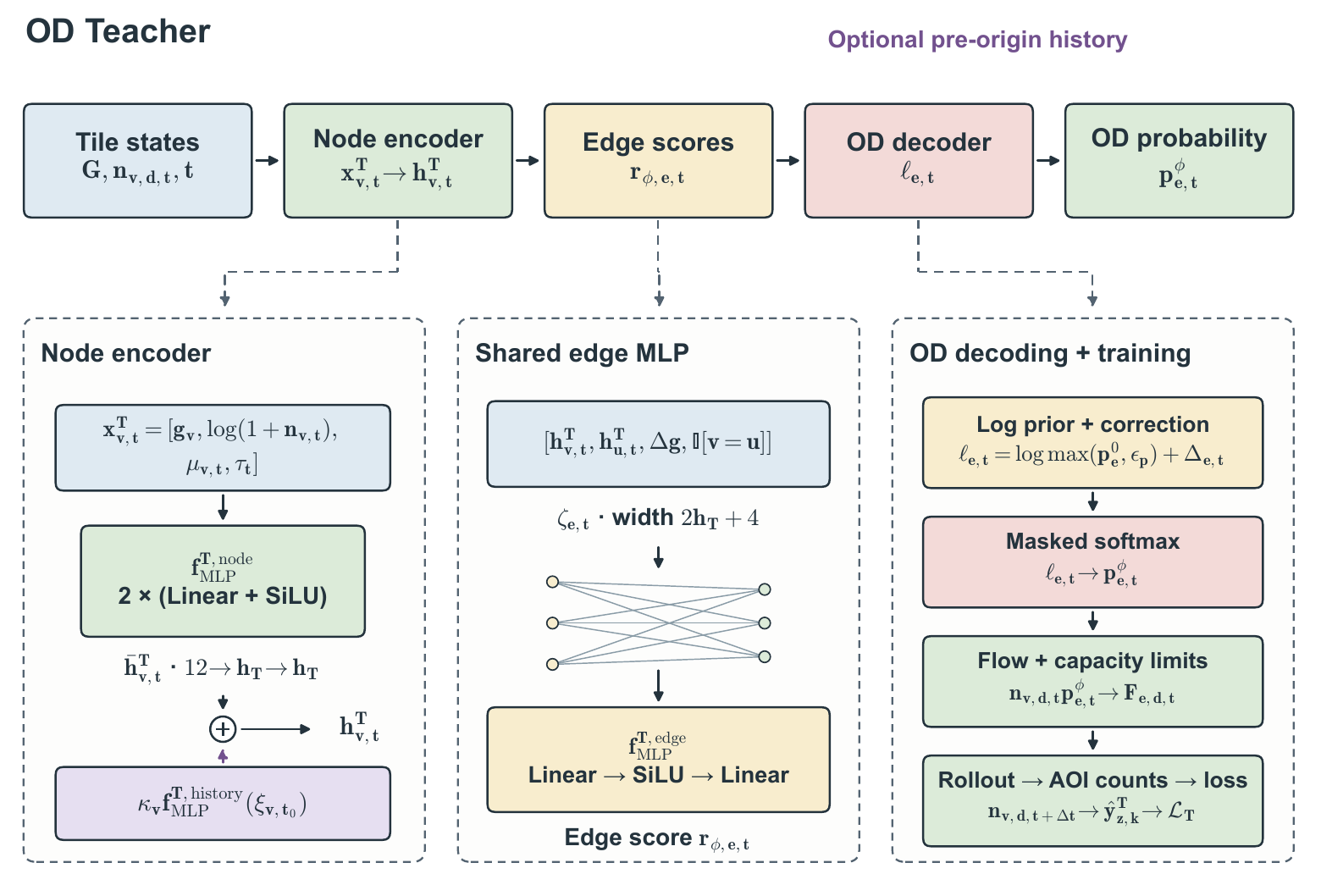}
\caption{OD Teacher architecture. Node features $x^T_{v,t}$ and edge features $\zeta_{e,t}$ follow Equations~\eqref{method:eq:teacher-input}--\eqref{method:eq:teacher-edge}; $\Delta g=g_{u,1:3}-g_{v,1:3}$. Edge scores are decoded into $p^\phi_{e,t}$ by Equation~\eqref{method:eq:teacher-prob}, then propagated and aggregated into AOI counts for training. The historical branch is optional; $h_T$ is the hidden width.}
\label{method:fig:teacher-architecture}
\end{figure}

AOI headcounts constrain aggregate crowd behavior but leave individual
actions underdetermined. The OD Teacher uses these counts to infer local
transfer probabilities on a coarse graph of spatial tiles. Its
trainable parameters are $\phi$, and superscript $T$ denotes Teacher
representations. Differentiable population propagation allows count errors
at later times to update these transfer preferences.
Figure~\ref{method:fig:teacher-architecture} shows the architecture.

\paragraph{Step 1: represent the scene as a transfer graph.}
The inputs are the scene map, initialized agents, floor links, AOI
boundaries, and simulator transitions from the training split. We partition
walkable space into computational tiles of reference width $l_{\mathrm{tile}}$,
splitting tiles at AOI and connectivity boundaries \footnote{In our experiments,
$l_{\mathrm{tile}}=32$ grid cells.}. Observed trajectory cells outside the
walkability mask are retained when constructing the graph. We define a
directed transfer graph $G=(V,E)$, where $V$ contains the tile nodes and an
additional departure node\footnote{This node receives departing agents.}. Each edge $e=(v\rightarrow u)\in E$ represents a permitted transfer from node $v$ to node $u$, rather than an observed
transfer event. The OD Teacher learns the probability of each permitted transfer.

For further illustration, we define a mapping
$g(s)$ assigns position $s$ to a tile and an affiliation matrix $H$ where entry $H_{zv}=1$ when tile $v$
belongs to AOI $z$, and zero otherwise, including the departure node.

\paragraph{Step 2: encode occupancy, destination mix, and time.}
For each physical tile $v$, the fixed map-attribute vector is
$g_v=[\tilde x_v,\tilde y_v,\tilde f_v,\tilde a_v,e_v^{\rm exit}]
\in\mathbb R^5$. Its five components are
\begin{itemize}
 \item $\tilde x_v=\bar x_v/L_x$: the tile centroid's horizontal
 coordinate, normalized by the map extent $L_x$.
 \item $\tilde y_v=\bar y_v/L_y$: the other planar centroid coordinate,
 normalized by the map extent $L_y$ on each floor.
 \item $\tilde f_v=f_v/\max(F-1,1)$: the zero-based floor index $f_v$,
 normalized by the number of floors $F$.
 \item $\tilde a_v=\log(1+A_v)/10$: the log-scaled tile size, where $A_v$
 is the number of grid cells in the tile. The divisor 10 is a fixed
 feature-normalization constant in the implementation.
 \item $e_v^{\rm exit}=\Ind[c_v>0]$: whether the tile permits departures,
 where $c_v$ is its departure capacity in agents per simulation step.
\end{itemize}
The centroid $(\bar x_v,\bar y_v)$ is the mean position of the tile's cells;
map extents are measured in the same grid units. These attributes describe
location, size, and departure capability. They are computed from the map
and its departure rules, and remain fixed during training. 

We learn a four-dimensional embedding for each of the $D$ destinations.
The one-hot vector $\mathbf e_d\in\{0,1\}^D$ for destination $d$ selects
the corresponding row of the trainable matrix $E^{\rm dest}\in\mathbb R^{D\times4}$:

\begin{equation}
 E^{\rm dest}_{d,:}=\mathbf e_d^\top E^{\rm dest},
 \label{method:eq:teacher-dest-embedding}
\end{equation}

Let $n_{v,d,t}$ be the current number, or propagated expected number, of
agents in tile $v$ assigned to destination $d$. Combine the fixed map
attributes, the current destination mix, and clock time as follows:

\begin{equation}
\begin{aligned}
 \mu_{v,t}
 &=\frac{\sum_{d=1}^{D}n_{v,d,t}E^{\rm dest}_{d,:}}
          {\max(n_{v,t},1)},\qquad n_{v,t}=\sum_d n_{v,d,t},\\
 \tau_t&=\left[\sin\!\left(\frac{2\pi t}{86400}\right),
                  \cos\!\left(\frac{2\pi t}{86400}\right)\right],\\
 x^T_{v,t}&=[g_v,\ \log(1+n_{v,t}),\ \mu_{v,t},\ \tau_t].
\end{aligned}
\label{method:eq:teacher-input}
\end{equation}

Destination-based population $\mu_{v,t}\in\mathbb R^4$
describes destination composition, allowing tiles with equal total counts
but different trip intents to receive different transfer preferences.
The temporal encoding $\tau_t\in\mathbb R^2$ uses clock time
$t$ in seconds and a daily period of 86400 seconds; sine and cosine avoid
a discontinuity at midnight. 
The resulting $x^T_{v,t}\in\mathbb R^{12}$ contains the five fixed map
attributes, one log count, four learned destination-summary features, and
two time features. 

\paragraph{Step 3: learn a shared nonlinear tile representation.}
The node network maps $x^T_{v,t}$ into a hidden representation:

\begin{equation}
 \bar h^T_{v,t}=f_{\mathrm{MLP}}^{T,\mathrm{node}}(x^T_{v,t}),
 \qquad \sigma_{\mathrm{SiLU}}(a)=a\operatorname{sigmoid}(a).
 \label{method:eq:teacher-node}
\end{equation}

$\bar h^T_{v,t}\in\mathbb R^{h_T}$ describes the tile before any optional
history contribution. When pre-origin counts are available, an optional
branch receives a fixed observation-summary vector
$f_{z,t_0}=[f_{z,t_0}^{(1)},\ldots,f_{z,t_0}^{(12)}]\in\mathbb R^{12}$
for AOI $z$ at forecast origin $t_0$, representing:
\begin{itemize}
 \item The latest valid count and the mean counts over 5, 30, 60, and
 300 minutes, each transformed by $\log(1+x)$ (five features).
 \item The count trend per minute over the last five minutes and the difference
 between the 5- and 30-minute means, each on a signed logarithmic scale (two).
 \item The fractions of expected observations available over 5, 30, and
 300 minutes (three).
 \item The age of the latest valid observation as a fraction of five hours,
 capped at one, and an indicator for any valid history in that window (two).
\end{itemize}

Map these AOI-level features to tiles:

\begin{equation}
\begin{aligned}
 \xi_{v,t_0}
 &=\frac{\sum_z H_{zv}f_{z,t_0}}{\max(\sum_z H_{zv},\epsilon)},\\
 h^T_{v,t}
 &=\bar h^T_{v,t}
 +\kappa_v f_{\mathrm{MLP}}^{T,\mathrm{history}}(\xi_{v,t_0}).
\end{aligned}
\label{method:eq:teacher-history}
\end{equation}

$\xi_{v,t_0}$ is the mean history feature of the AOIs covering tile $v$.
The gate $\kappa_v$ is the final component of $\xi_{v,t_0}$ clipped to
$[0,1]$. It is the fraction of covering AOIs with at least one valid
observation in the preceding five hours. A tile without AOI coverage receives
zero history correction. The gated history representation is added to
$\bar h^T_{v,t}$ to obtain $h^T_{v,t}$. These fixed pre-origin
features condition routing throughout rollout without introducing future
counts. 

\paragraph{Step 4: score each permitted transfer from both endpoint states.}
For edge $e=(v\rightarrow u)$, concatenate the source and receiver
representations with relative geometry:

\begin{equation}
\begin{aligned}
 \zeta_{e,t}
 &=[h^T_{v,t},\ h^T_{u,t},\ g_{u,1:3}-g_{v,1:3},\ \Ind[v=u]],\\
 r_{\phi,e,t}
 &=f_{\mathrm{MLP}}^{T,\mathrm{edge}}(\zeta_{e,t}).
\end{aligned}
\label{method:eq:teacher-edge}
\end{equation}

$\zeta_{e,t}\in\mathbb R^{2h_T+4}$ is the edge input.
The $g_{u,1:3}-g_{v,1:3}$ describes direction and floor.
The indicator $\Ind[v=u]$ identifies staying. 
Its scalar output $r_{\phi,e,t}$ is a learned score correction. Reading both endpoints lets routing depend on conditions on both sides of a boundary. Shared edge parameters apply the same rule across
the graph, and zero-initialized output parameters initially preserve the prior.

\paragraph{Step 5: normalize prior-corrected scores into OD probabilities.}
Let $E_t(v)$ contain the currently permitted outgoing edges of source $v$,
including its stay edge. We bound the learned correction using tanh
soft-capping. Tanh-based logit clipping was used by Bello et
al.~\cite{bello2016}, and the scaled form $c\tanh(r/c)$ \footnote{$c=4$ in our experiment setting} is explicitly
described in Gemma~2~\cite{gemma22024}. Here the cap applies only to the
learned correction, which is then added to the logarithm of prior $p^0_e$:

\begin{equation}
\begin{aligned}
 \Delta_{e,t}&=c\tanh(r_{\phi,e,t}/c),\qquad
 \ell_{e,t}=\log\max(p^0_e,\epsilon_p)+\Delta_{e,t},\\
 p^\phi_{e,t}
 &=\begin{cases}
 \displaystyle\frac{\exp(\ell_{e,t})}
 {\sum_{e'\in E_t(v)}\exp(\ell_{e',t})},&e\in E_t(v),\\[3pt]
 0,&e\notin E_t(v),
 \end{cases}\qquad v=\operatorname{src}(e).
\end{aligned}
\label{method:eq:teacher-prob}
\end{equation}

$\Delta_{e,t}$ is a bounded correction, $c>0$ is its maximum magnitude,
and $\tanh$ maps its argument to $(-1,1)$.
$\ell_{e,t}$ is the resulting log score; $\epsilon_p=10^{-9}$ makes its
logarithm finite even for a zero prior. Softmax over $E_t(v)$ produces
$p^\phi_{e,t}$, the probability that an agent at source $v$ is assigned
to edge $e$ in this coarse step.

Equivalently, $p^\phi_{e,t}\propto\max(p^0_e,\epsilon_p)\exp(\Delta_{e,t})$.
Thus learning reweights the simulator prior. The bound limits abrupt log-score
changes but does not alone keep the normalized distribution close to the prior.

\paragraph{Step 6: convert probabilities to flows subject to departure capacity.}
Multiplying source count by probability gives demanded flow
$F^{\rm raw}_{e,d,t}=n_{\operatorname{src}(e),d,t}p^\phi_{e,t}$,
in agents per simulation step. For departure source $v$,
$\mathcal D_v^{\rm exit}$ is the set of destinations eligible to depart
there, and $\eta_{v,d}=\Ind[d\in\mathcal D_v^{\rm exit}]$ enforces this
eligibility. Let $Q_{v,t}$ be the sum of eligible demanded departure flows
from $v$ over destinations, and $c_v$ the permitted departures per step:

\begin{equation}
 \gamma_{v,t}=\min\left(1,\frac{c_v}{\max(Q_{v,t},\epsilon)}\right),
 \qquad
 F_{e,d,t}=F^{\rm raw}_{e,d,t}\eta_{v,d}\gamma_{v,t}
 \quad(e:v\rightarrow v_\partial).
 \label{method:eq:exit-capacity}
\end{equation}

The factor $\gamma_{v,t}\in[0,1]$ leaves demand unchanged when capacity
is sufficient and reduces it proportionally otherwise. The output
$F_{e,d,t}$ is accepted departure flow. Ineligible and excessive departure
demand is returned to the source stay edge; non-departure flows retain their
raw values. This conserves the total agent count while enforcing the departure rate.
Without the bound, the Teacher could lower AOI count error by making too
many agents leave instantly: the counts might fit while the implied dynamics
violate the simulator's throughput.

\paragraph{Step 7: propagate population without creating agents.}
Let $b_{v,d,t}$ be the externally scheduled number of destination-$d$ arrivals
to tile $v$ during the step from $t$ to $t+\Delta t$, where $\Delta t$ is
the simulation interval. Given accepted flows, update

\begin{equation}
 n_{v,d,t+\Delta t}
 =b_{v,d,t}+\sum_{e:\,\operatorname{dst}(e)=v}F_{e,d,t}.
 \label{method:eq:teacher-rollout}
\end{equation}

The sum includes every incoming edge, including staying and returned demand.
Its output $n_{v,d,t+\Delta t}$ is the next expected tile occupancy.
Repeating this update makes later macroscopic predictions depend on earlier microscopic decisions.

\paragraph{Step 8: learn transfer preferences from observed regional counts.}
At observation time $t_k$, aggregate tile predictions using the fixed AOI
map: $\hat y^T_{z,k}=\sum_v H_{zv}\sum_d n_{v,d,t_k}$.
Here $z$ indexes AOIs, $k$ indexes observation times, $\hat y^T$ is the
predicted value, and $y_{z,k}$ is its observed target.
The mask $m_{z,k}=\Ind[y_{z,k}\text{ is observed and valid}]$ distinguishes
missing measurements from measured zeros. Define the fixed residual scale
$s_z=\sqrt{1+\overline y^{\,\rm train}_z}$, where
$\overline y^{\,\rm train}_z$ is the mean valid training count for AOI $z$:

\begin{equation}
 \mathcal L_{\rm AOI}^{T}
 =\frac{1}{|\mathcal Z_+|}
 \sum_{z\in\mathcal Z_+}
 \frac{1}{\sum_k m_{z,k}}
 \sum_k m_{z,k}
 \Hub\!\left(\frac{\hat y^T_{z,k}-y_{z,k}}{s_z}\right),
 \quad
 \mathcal Z_+=\{z:\sum_km_{z,k}>0\}.
 \label{method:eq:teacher-aoi}
\end{equation}

$\mathcal Z_+$ contains AOIs with at least one valid observation. Consequently, regions contribute equally
despite unequal measurement coverage. Dividing count residuals by $s_z$
reduces dominance by large regions. Huber loss is applied to limit the influence of unusually large errors.

AOI counts alone can be consistent with several different transfer
patterns. To discourage unsupported changes in routing, we penalize
divergence from the simulator transition prior $p^0_e$ defined in Step 1.
Let $\bar p_{e,t}$ be the accepted outgoing transfer probability after
departure constraints, including demand returned to the stay edge. At an
occupied source $v=\operatorname{src}(e)$,
$\bar p_{e,t}=\sum_d F_{e,d,t}/n_{v,t}$; at an empty source, use the
proposed probability $p^\phi_{e,t}$. The regularizer used by the rollout is
\begin{equation}
\begin{aligned}
 w_{e,t}&=\operatorname{sg}\!\left[n_{\operatorname{src}(e),t+\Delta t}\right],\\
 \mathcal L_{\rm edge\text{-}prior}
 &=\frac{1}{|\mathcal T_{\rm roll}|}
   \sum_{t\in\mathcal T_{\rm roll}}
   \frac{\displaystyle\sum_{e\in E}w_{e,t}\bar p_{e,t}
     \log\!\frac{\max(\bar p_{e,t},\epsilon_p)}{\max(p^0_e,\epsilon_p)}}
        {\displaystyle\max\!\left(\sum_{e\in E}w_{e,t},1\right)}.
\end{aligned}
\label{method:eq:teacher-edge-prior}
\end{equation}
Here $\mathcal T_{\rm roll}$ contains all simulated decision times,
and $\epsilon_p$ is the numerical floor from Step 5.
The operator $\operatorname{sg}$ keeps its input value but stops its
gradient. Following the implementation, weights use post-update source
counts and are normalized over edges; more heavily occupied source tiles therefore
contribute more strongly. At each source, the inner terms compare its
accepted outgoing distribution with the simulator prior using KL divergence.
The outer average combines these penalties over the rollout. This soft
regularizer favors prior-consistent transfers while allowing improvements
supported by observed counts.

The destination embedding table is learned jointly with the Teacher's
MLPs. Let $\phi_{\rm rest}$ denote the MLP parameters, so that
$\phi=(E^{\rm dest},\phi_{\rm rest})$. The complete training objective is
\begin{equation}
 \min_{E^{\rm dest},\,\phi_{\rm rest}}\mathcal L_T,
 \qquad
 \mathcal L_T=\mathcal L_{\rm AOI}^{T}
   +\lambda_T\mathcal L_{\rm edge\text{-}prior}.
 \label{method:eq:teacher-embedding-learning}
\end{equation}
The coefficient $\lambda_T\geq0$ balances count fitting against the
prior regularizer in Equation~\eqref{method:eq:teacher-edge-prior}.
Optimize $\phi$ through the count rollout, then freeze it. The resulting probabilities constrain plausible
flows; count supervision alone does not identify the true individual routes.

\FloatBarrier

\subsection{Reachability calibration: make coarse targets locally reachable}
\label{method:sec:projection}

The OD Teacher may predict more transfers along an edge than the number
of agents who can traverse it in one step. Reachability calibration adjusts
these targets using current agent positions and requires no additional training.

\paragraph{Step 1: count agents who can traverse each edge.}
The current scene $S_t$ supplies active agents $\mathcal A_t$ and their
positions $s_{i,t}$. For each agent, $\mathcal A_{i,t}$ is the set of
legal candidate actions, determined by the map, movement range, floor-link
direction, and exit eligibility. Unlike $\mathcal A_t$, this set contains
actions available to agent $i$. A candidate $a$ specifies a class and, for MOVE, an
offset. The map $e(i,a)$ assigns it to a coarse graph edge; $\bot$ denotes
an action without a represented edge. Compute

\begin{equation}
 C_{e,t}
 =\sum_{i:\,g(s_{i,t})=\operatorname{src}(e)}
 \Ind[\exists a\in\mathcal A_{i,t}:e(i,a)=e].
 \label{method:eq:edge-cap}
\end{equation}

$C_{e,t}$ counts source agents with at least one action realizing $e$.
The condition $g(s_{i,t})=\operatorname{src}(e)$ selects its source tile,
and $\exists$ means that at least one such legal action exists.
Each agent contributes at most one to this edge's count, even when many
candidate displacement cells realize the same transfer. Thus $C_{e,t}$
bounds the number of agents who can traverse the edge in one step.

\paragraph{Step 2: cap flow demand and return the excess to staying.}
Teacher demand is
$D_{e,t}=n_{\operatorname{src}(e),t}p^\phi_{e,t}$, the expected number of
source agents assigned to $e$. The symbol $D_{e,t}$ denotes edge demand,
whereas the unindexed $D$ above denotes the number of destinations. Apply

\begin{equation}
 \begin{split}
 \bar F_{e,t}&=\min(D_{e,t},C_{e,t}),\\
 R_{v,t}&=\sum_{e:\,\operatorname{src}(e)=v}
          (D_{e,t}-\bar F_{e,t}),\\
 F^\star_{e,t}&=\bar F_{e,t}
                +\Ind[e=(v,v)]R_{v,t},\qquad
 p^\star_{e,t}=\frac{F^\star_{e,t}}{\max(n_{v,t},\epsilon)}.
 \end{split}
 \label{method:eq:projection}
\end{equation}

It produces capped flow $\bar F_{e,t}$, no larger than either
demand or individual reachability, sums rejected demand into
$R_{v,t}$ for source $v$ and further returns this amount to stay edge $(v,v)$
and produces target flow $F^\star_{e,t}$. Dividing by source count gives the
target probability $p^\star_{e,t}$, with $v=\operatorname{src}(e)$ and
$\epsilon>0$ protecting empty nodes.

\subsection{SIRN: sparse social corrections to the frozen prior}
\label{method:sec:stage2}

\begin{figure}[htbp]
\centering
\includegraphics[width=0.98\linewidth]{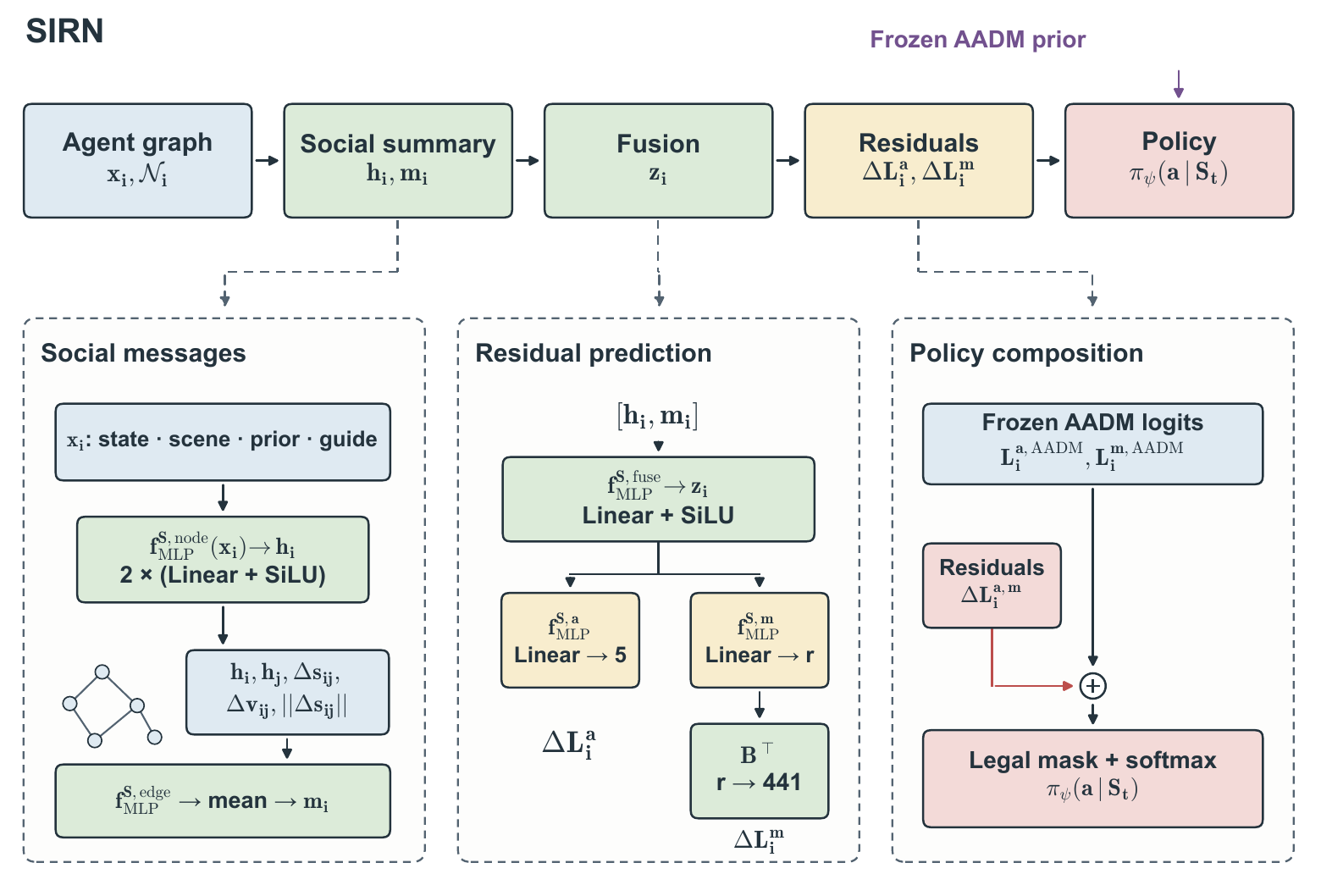}
\caption{SIRN architecture. The features $x_i$ include individual state,
local context, AADM outputs, and Teacher summaries. Equation~\eqref{method:eq:social}
encodes these inputs into individual and social representations and adds
the predicted residuals to AADM scores, producing
$\widetilde L_i^a,\widetilde L_i^m$. Legal masking and softmax produce
$\pi_\psi$. The notation $a,m$ groups the action and MOVE branches;
$r$ is the residual rank.}
\label{method:fig:sirn-architecture}
\end{figure}

SIRN adjusts AADM's individual scores using explicit neighboring agents.
It learns an additive correction instead of replacing the pretrained rule,
so aggregate supervision can modify social behavior while retaining the
individual prior. Its parameters are $\psi$;
superscript $S$ identifies its neural modules.
Figure~\ref{method:fig:sirn-architecture} shows the network.

\paragraph{Step 1: construct a bounded interaction neighborhood.}
From scene $S_t$, retain same-floor neighbors within 12 cells, with at most
$K=12$ neighbors for each agent. Let $\mathcal N_i$ be agent
$i$'s neighbor set, and $N=|\mathcal A_t|$ the active population. This gives
at most $NK$ directed interactions instead of all $N^2$ pairs.
The input vector $x_i$ concatenates the following information:
\begin{itemize}
 \item The agent's current position and velocity.
 \item AADM action probabilities and summaries of its MOVE distribution.
 \item The destination belief $p_\theta(d\mid h_{i,\leq t})$ from AADM.
 \item The number of nearby agents, $|\mathcal N_i|$.
 \item Local crowd and scene context.
 \item OD Teacher guidance derived from $p^\phi_{e,t}$, including transfer
 direction, stay and departure preferences, and transfer uncertainty.
\end{itemize}
Teacher guidance uses the current predicted transfer distribution, without
future observed counts. The bounded neighborhood exposes local interactions
while limiting computation as population grows.

\paragraph{Step 2: aggregate interactions and predict additive corrections.}
Given node inputs $x_i$, neighbor states, and frozen AADM logits, compute

\begin{equation}
 \begin{split}
 h_i&=f_{\mathrm{MLP}}^{S,\mathrm{node}}(x_i),\\
 m_i&=\frac{1}{\max(1,|\mathcal N_i|)}
       \sum_{j\in\mathcal N_i}
       f_{\mathrm{MLP}}^{S,\mathrm{edge}}
       ([h_i,h_j,\Delta s_{ij},\Delta v_{ij},\|\Delta s_{ij}\|]),\\
 z_i&=f_{\mathrm{MLP}}^{S,\mathrm{fuse}}([h_i,m_i]),\\
 \widetilde L^a_i&=L^{a,\AADM}_i+
                         f_{\mathrm{MLP}}^{S,a}(z_i),\\
 \widetilde L^m_i&=L^{m,\AADM}_i+B^\top
                         f_{\mathrm{MLP}}^{S,m}(z_i).
 \end{split}
 \label{method:eq:social}
\end{equation}

The $h_i$ is a learned embedding encodes each agent's context.
The $m_i$ encodes the neighborhood information through edges~\cite{gilmer2017} where $j$ indexes neighbors and
$\Delta s_{ij}$ and $\Delta v_{ij}$ denote the neighbor's planar position
and velocity relative to agent $i$, normalized by the fixed motion
scale. The joint encoding of context and neighborhood information $z_i$ is further used to predict the residual of action logit $L^{a,AADM}_{i}$ and $L^{m,AADM}_{i}$ .
Here $B\in\mathbb R^{r\times(2r_i+1)^2}$ is a learned spatial basis, $r$ is the output feature dimension of $f_{\mathrm{MLP}}^{S,m}(\cdot)$, and $\top$ denotes transpose. Predicting $r$ coefficients and expanding
them through $B^\top$ produces the full movement correction with
a smaller output head. The destination head is frozen and not adjusted here.

\paragraph{Step 3: decode the corrected scores and execute actions.}
Apply legal masks and the factorized softmax in
Equation~\eqref{method:eq:aadm-policy} to the Step 2 scores
$\widetilde L_i^a$ and $\widetilde L_i^m$. This produces the policy
$\pi_\psi(a\mid S_t)$ over complete individual actions, with five
action-class probabilities and a conditional MOVE distribution.
Each agent samples one action; the simulator checks the joint
proposals and advances the scene using $\mathcal T_{\mathcal E}$.
Repeating Steps 1--3 produces a closed-loop rollout. Frozen AADM and
Teacher supply the prior and input features, while SIRN supplies the
trainable corrections.

The next subsection trains SIRN by aggregating this policy's action
probabilities into flows and comparing them with the calibrated Teacher
targets $F^\star,p^\star$.

\FloatBarrier

\subsection{Flow distillation: train the agent policy from aggregate transfer targets}
\label{method:sec:distillation}

Flow distillation fine-tunes SIRN as the student network~\cite{hinton2015}.
Section~\ref{method:sec:stage2}. Its parameters $\psi$ produce score
corrections to the frozen AADM prior, together forming the individual
policy $\pi_\psi(a\mid S_t)$. The OD Teacher from
Section~\ref{method:sec:teacher} supplies the calibrated transfer targets
$F^\star,p^\star$.

We aggregate the individual
policy's action probabilities into expected edge flows and compare them
with the Teacher targets on the same edge sets. Accordingly, $P^S$ denotes
the transfer distribution induced by the SIRN-corrected policy, while
$P^T$ denotes the Teacher target distribution. This comparison trains
individual behavior from macroscopic supervision without requiring real
agent-level action labels.

\paragraph{Step 1: aggregate individual actions into expected edge flow.}
Given current policy $\pi_\psi$, legal actions $\mathcal A_{i,t}$, and
the action-to-edge map $e(i,a)$, compute

\begin{equation}
 \widehat F_{e,t}(\psi)=
 \sum_{i\in\mathcal A_t}
 \sum_{a\in\mathcal A_{i,t}}
 \pi_\psi(a\mid S_t)
 \Ind[e(i,a)=e].
 \label{method:eq:expected-flow}
\end{equation}

The output $\widehat F_{e,t}(\psi)$ is the expected proposed flow by aggregating all possible actions of all active agents $\mathcal A_t$ in each step. Several displacement cells may contribute to the same edge.
Summing probabilities, rather than sampled crossings, makes this quantity
differentiable with respect to $\psi$. 

\paragraph{Step 2: normalize both models over the same edge sets.}
For source tile $v$, let $E^+_{v,t}$ contain the outgoing edges that at
least one current legal action can realize. Normalize the policy and
Teacher flows over this shared set:

\begin{equation}
 P^S_{e,t}=
 \frac{\widehat F_{e,t}}{\sum_{e'\in E^+_{v,t}}\widehat F_{e',t}},
 \quad
 P^T_{e,t}=
 \frac{n_{v,t}p^\star_{e,t}}
 {\sum_{e'\in E^+_{v,t}}n_{v,t}p^\star_{e',t}}.
 \label{method:eq:supported-flow}
\end{equation}

$P^S_{e,t}$ is the outgoing distribution induced by the SIRN-corrected
policy, and $P^T_{e,t}$ is the calibrated Teacher distribution. The Teacher numerator $n_{v,t}p^\star_{e,t}=F^\star_{e,t}$
is its calibrated flow, and each denominator sums the corresponding model's
flow over the same edges $e'\in E^+_{v,t}$. This comparison isolates routing preference on edges
both models can represent. Conditioning on common
edges is necessary because different available edges would otherwise
produce a mismatch unrelated to the learned behavior.

\paragraph{Step 3: match transfers while preserving the individual prior.}
Let $V_+$ contain source tiles with $n_{v,t}>0$, nonempty edge sets
$E^+_{v,t}$, and positive normalization denominators in Step 2. Compare
the SIRN-corrected policy probabilities with the Teacher targets on these
edges while regularizing the individual policy:

\begin{equation}
 \begin{split}
 \mathcal L_{\rm flow}
 &=\frac{
 \sum_{v\in V_+}n_{v,t}|E^+_{v,t}|^{-1}
 \sum_{e\in E^+_{v,t}}\Hub(P^S_{e,t}-P^T_{e,t})
 }{\sum_{v\in V_+}n_{v,t}},\\
 \mathcal L_{\rm prior}
 &=\frac{\sum_{i\in\mathcal A_t}\KL\!\left(
  \pi_\psi(\cdot\mid S_t)\,\|\,\pi_{\AADM}(\cdot\mid h_{i,\leq t})
  \right)}{|\mathcal A_t|},\\
 \mathcal L_{\rm distill}
 &=\mathcal L_{\rm flow}+\lambda_{\rm prior}\mathcal L_{\rm prior}.
 \end{split}
 \label{method:eq:distill}
\end{equation}

$\mathcal L_{\rm flow}$ first averages the Huber difference between
$P^S_{e,t}$ and $P^T_{e,t}$ over the edges in $E^+_{v,t}$ for each source
tile. It then averages these tile-level errors with weights proportional
to the current counts $n_{v,t}$. The factor $|E^+_{v,t}|^{-1}$ accounts
for different numbers of outgoing edges, while division by
$\sum_{v\in V_+}n_{v,t}$ normalizes the population weights.
If no valid source exists, this flow term supplies no update.

$\mathcal L_{\rm prior}$ averages the KL divergence from SIRN to frozen
policy $\pi_{\AADM}$ over the $|\mathcal A_t|$ active agents.
The dot in $\pi(\cdot\mid\ldots)$ means the full action distribution,
including conditional MOVE offsets; both policies use the same legal action set.
$\lambda_{\rm prior}\geq0$ balances this constraint against flow matching.
The output $\mathcal L_{\rm distill}$ updates $\psi$ while $\theta$ and
$\phi$ stay fixed. Distillation therefore matches induced flow distributions;
it does not copy the Teacher's network weights into SIRN.

\paragraph{Step 4: refresh training states using the evolving policy.}
Periodically execute $\pi_\psi$ through simulator transition~\cite{ross2011}
$\mathcal T_{\mathcal E}$, where $\mathcal E$ is the fixed environment,
and retain visited scenes $S_t$. Recompute AADM scores, Teacher guidance,
legal actions, and calibrated targets on those scenes. 
In Algorithm~\ref{method:alg:distill}, $j_{\rm ep}$ indexes outer training
epochs and $J_{\rm dist}$ is their final index. Each training anchor is an
initialized scene at a forecast origin. State collection is discrete;
gradients are taken through the probability-to-flow calculation at each
retained state, not through the full executed trajectory.

\begin{algorithm}[htbp]
\caption{Reachability-calibrated flow distillation with refreshed hard-rollout states}
\label{method:alg:distill}
\begin{algorithmic}[1]
\Require Frozen AADM, trained OD Teacher, aligned training scenes, map, AOI masks
\State Build static graph $G$, edge prior $p^0$, fixed AOI operator $H$
\State Cache initial agent states and legal action-to-edge maps
\For{$j_{\rm ep}=0,\ldots,J_{\rm dist}$}
 \If{$j_{\rm ep}$ is a refresh epoch}
  \For{each training anchor}
   \State Roll out the current policy through $\mathcal T_{\mathcal E}$
   \State Retain periodic visited states and their AADM logits
  \EndFor
 \EndIf
 \For{each initial or refreshed state $S_t$}
  \State Compute teacher $p^\phi_{e,t}$ from current graph population
  \State Compute legal $\mathcal A_{i,t}$, $e(i,a)$ and capacities $C_{e,t}$
  \State Calibrate $p^\phi_{e,t}$ for one-step reachability by \eqref{method:eq:projection}
  \State Compute the corrected scores using \eqref{method:eq:social} and decode $\pi_\psi$
  \State Aggregate all action probabilities into $\widehat F_{e,t}$ by
         \eqref{method:eq:expected-flow}
  \State Update SIRN with \eqref{method:eq:distill}
 \EndFor
\EndFor
\State \Return distilled policy; keep AADM and teacher frozen
\end{algorithmic}
\end{algorithm}
\FloatBarrier

\subsection{PPO: calibrate the policy using executed outcomes}
\label{method:sec:rl}

Flow distillation supervises expected proposals, but the simulator may reject
competing actions and thereby change later occupancy. In order to actually optimizing AOI-level goals, rather than tile-level goal, PPO is the final
policy-refinement stage that optimize the long trajectory behaviors. AOI errors define the reward for SIRN. The policy-gradient update uses
sampled action probabilities~\cite{williams1992} and requires no
backpropagation through discrete movement or conflict resolution.

\paragraph{Step 1: collect executed trajectories.}
Initialize $\pi_\psi$ from the distilled policy $\pi_0$ and retain
$\pi_{\rm ref}=\pi_0$ throughout PPO. At each collection round, freeze
$\pi_{\rm old}\gets\pi_\psi$ and simulate
\begin{equation}
 a_{i,t}\sim\pi_{\rm old}(\cdot\mid S_t),\quad i\in\mathcal A_t,
 \qquad
 S_{t+1}=\mathcal T_{\mathcal E}
 \big(S_t,\{a_{i,t}\}_{i\in\mathcal A_t},B_t\big).
 \label{method:eq:ppo-collection}
\end{equation}
Here $t$ indexes decisions at interval $\Delta t$, $\mathcal A_t$ is the
active population, $a_{i,t}$ is a complete individual action, and $B_t$
contains scheduled arrivals and facility conditions. All actions use the
same scene $S_t$; joint execution produces $S_{t+1}$. Store the states,
actions, old probabilities, and rejection indicators for the policy update.

\paragraph{Step 2: assign rewards from executed AOI count changes.}
Let $o_{i,z,t}$ indicate that agent $i$ is active inside
$\mathrm{AOI}_z$, taking zero after departure. Compute the post-action
count and each agent's accepted membership change:
\begin{equation}
 \hat y_{z,t+1}=\sum_{j\in\mathcal A_{t+1}}o_{j,z,t+1},
 \qquad
 \delta_{i,z,t}=o_{i,z,t+1}-o_{i,z,t}.
 \label{method:eq:ppo-count-contribution}
\end{equation}
Thus $\delta_{i,z,t}$ equals $+1$ for entry, $-1$ for departure, and zero
for unchanged membership or rejection. Scheduled arrivals contribute to
$\hat y$ but receive no action credit. With observed count $y_{z,t+1}$,
valid AOI set $\mathcal V_{t+1}$, and fixed scale $s_z$ from
Equation~\eqref{method:eq:teacher-aoi}, define
\begin{equation}
\begin{split}
 r_{i,t}={}&\frac{1}{|\mathcal V_{t+1}|}
 \sum_{z\in\mathcal V_{t+1}}
 \left[
 \Hub\!\left(\frac{\hat y_{z,t+1}-\delta_{i,z,t}-y_{z,t+1}}{s_z}\right)
 -\Hub\!\left(\frac{\hat y_{z,t+1}-y_{z,t+1}}{s_z}\right)
 \right]\\
 &-\lambda_{\rm block}\Ind[\text{action }a_{i,t}\text{ rejected}].
\end{split}
\label{method:eq:reward}
\end{equation}
The bracket compares count error without the accepted contribution against
actual executed error, rewarding contributions that reduce it. This is an
algebraic measure of immediate contribution, without resimulating other
agents. The count term is zero if no observation is valid;
$\lambda_{\rm block}=0.05$ penalizes rejected actions.

\paragraph{Step 3: estimate returns and advantages.}
Include later rewards to account for an action's subsequent consequences:
\begin{equation}
 G_{i,t}=\sum_{\tau=t}^{H_{\rm RL}-1}\gamma^{\tau-t}r_{i,\tau},
 \qquad \gamma=0.99.
 \label{method:eq:ppo-return}
\end{equation}
$H_{\rm RL}$ is the collected number of decisions, $\tau$ indexes later
steps, and $\gamma$ discounts future rewards. Rewards after trip completion
are zero. Fit a critic $V_\omega(S_t)$ to the scene's mean return:
\begin{equation}
 \bar G_t=\frac{1}{|\mathcal A_t|}\sum_{i\in\mathcal A_t}G_{i,t},
 \qquad
 \mathcal L_V=\frac{1}{|\mathcal T_+|}
 \sum_{t\in\mathcal T_+}\big(V_\omega(S_t)-\bar G_t\big)^2.
 \label{method:eq:ppo-critic}
\end{equation}
Here $\omega$ is the critic's trainable parameter set, $\bar G_t$ is the
mean active-agent return, and $\mathcal T_+$ contains collected
scene--step records with active agents. Returns remain fixed while
minimizing $\mathcal L_V$. Subtract this baseline and normalize:
\begin{equation}
 \tilde A_{i,t}=G_{i,t}-V_\omega(S_t),
 \qquad
 A_{i,t}=\frac{\tilde A_{i,t}-\mu_A}{\max(\sigma_A,\epsilon)}.
 \label{method:eq:advantage}
\end{equation}
$\mu_A$ and $\sigma_A$ are the mean and standard deviation of
$\tilde A_{i,t}$ across active agent--step samples; $\epsilon>0$
protects the denominator. Baseline subtraction reduces update variance,
and normalization controls its scale. Hold $A_{i,t}$ fixed during the
SIRN update.

\paragraph{Step 4: update SIRN with clipped PPO.}
Compare each recorded action's current probability with its sampling probability:
\begin{equation}
 \rho_{i,t}=
 \frac{\pi_\psi(a_{i,t}\mid S_t)}
      {\pi_{\rm old}(a_{i,t}\mid S_t)}.
 \label{method:eq:ppo-ratio}
\end{equation}
Both probabilities use the same state and legal action set; for MOVE,
they include the class and conditional displacement probabilities.
Using $A_{i,t}$ from Step 3, minimize~\cite{schulman2017}
\begin{equation}
\begin{split}
 \mathcal L_{\rm PPO}={}&-\mathbb E_{i,t}
 \min\big\{\rho_{i,t}A_{i,t},
  \operatorname{clip}(\rho_{i,t},1-\varepsilon,1+\varepsilon)A_{i,t}\big\}\\
 &-\lambda_H\mathbb E_{i,t}\mathcal H[\pi_\psi(\cdot\mid S_t)]
 +\lambda_{\rm ref}\mathbb E_{i,t}
 \KL\!\big(\pi_\psi(\cdot\mid S_t)\,\|\,\pi_{\rm ref}(\cdot\mid S_t)\big).
\end{split}
\label{method:eq:ppo}
\end{equation}
$\mathbb E_{i,t}$ averages active agent--step samples. The terms are
\begin{itemize}
 \item \textbf{Clipped policy loss}: increases the probability of positive-advantage
 actions and decreases that of negative-advantage actions. The clipping width
 $\varepsilon=0.2$ limits incentives for large changes from $\pi_{\rm old}$.
 \item \textbf{Entropy bonus}: $\mathcal H[P]=-\sum_aP(a)\log P(a)$ with
 $\lambda_H=0.001$ preserves exploration.
 \item \textbf{Reference penalty}: the KL term with $\lambda_{\rm ref}=0.02$
 discourages drift from the distilled policy $\pi_{\rm ref}$.
\end{itemize}
Only SIRN parameters $\psi$ receive the policy gradients; AADM and Teacher
remain frozen. The critic is trained separately through $\mathcal L_V$.
Refresh $\pi_{\rm old}$ and collect new trajectories after each update
round, while keeping $\pi_{\rm ref}$ fixed. This optimizes action
probabilities without differentiating discrete simulator operations.

\paragraph{Step 5: select by executed validation accuracy.}
Evaluate distilled and PPO checkpoints on identical validation scenes,
rollout seeds, and observation times:
\begin{equation}
 \operatorname{MAE}_{\rm val}(\psi)=
 \frac{1}{|\mathcal Z_{\rm val}|}
 \sum_{z\in\mathcal Z_{\rm val}}
 \frac{1}{|\mathcal K_z^{\rm val}|}
 \sum_{k\in\mathcal K_z^{\rm val}}
 \big|\hat y^{\psi}_{z,k}-y_{z,k}\big|.
 \label{method:eq:ppo-selection}
\end{equation}
$\mathcal Z_{\rm val}$ contains AOIs with valid labels;
$\mathcal K_z^{\rm val}$ indexes valid origin--time records and rollout
seeds for AOI $z$. The terms $\hat y^\psi_{z,k}$ and $y_{z,k}$ are
executed and observed counts. Select the lowest-MAE checkpoint, including
the distilled checkpoint among candidates. Selection uses validation
counts because a lower PPO loss need not improve executed forecasts;
the test set remains reserved for evaluation.

\begin{algorithm}[htbp]
\caption{Executed AOI feedback for PPO refinement of SIRN}
\label{method:alg:ppo}
\begin{algorithmic}[1]
\Require Distilled policy $\pi_0$, frozen AADM and Teacher, training and validation scenes
\State Initialize $\pi_\psi\gets\pi_0$, $\pi_{\rm ref}\gets\pi_0$, and critic $V_\omega$
\For{each collection round}
 \State Freeze $\pi_{\rm old}\gets\pi_\psi$ for trajectory collection
 \For{each training scene and decision step $t$}
  \State Sample actions and execute the joint transition using \eqref{method:eq:ppo-collection}
  \State Compute post-action counts and contributions using \eqref{method:eq:ppo-count-contribution}
  \State Compute rewards using \eqref{method:eq:reward}; store actions and old probabilities
 \EndFor
 \State Compute returns using \eqref{method:eq:ppo-return}
 \State Fit the critic using \eqref{method:eq:ppo-critic}; compute \eqref{method:eq:advantage}
 \State Update SIRN using \eqref{method:eq:ppo-ratio} and \eqref{method:eq:ppo}
\EndFor
\State Execute candidate checkpoints on validation scenes and select by \eqref{method:eq:ppo-selection}
\State \Return selected SIRN checkpoint with frozen AADM and Teacher
\end{algorithmic}
\end{algorithm}
\FloatBarrier

\subsection{Computational complexity and overall algorithm}
\label{method:sec:scope}

Let $N$ be the active population, $K$ the neighbor bound,
$A=(2r_i+1)^2$ the displacement-field size, and $|E|$ the coarse-edge count.
Sparse interactions store $O(NK)$ messages, movement fields store $O(NA)$
scores, and the OD Teacher stores $O(|E|)$ edge states. Per-step storage is
therefore $O(NK+NA+|E|)$, excluding AADM history, local patches, and
training activations. The neighbor bound avoids an $O(N^2)$ interaction
representation.

Algorithm~\ref{method:alg:overall} connects the training stages and the final
rollout. The parameters $\theta$, $\phi$, and $\psi$ belong to AADM,
the OD Teacher, and SIRN, respectively. Each stage passes its learned
outputs to the next stage; prediction uses the selected frozen models.

\begin{algorithm}[htbp]
\caption{Training and prediction with Neuro-Simulator}
\label{method:alg:overall}
\begin{algorithmic}[1]
\Require Environment $\mathcal E$, AOI map $H$, scheduled demand $B_t$,
         training and validation scenes with observed counts $\mathcal D_M$
\Ensure Frozen AADM and OD Teacher, selected SIRN, and simulation history
\State \textbf{Generate microscopic supervision}
\State Execute the rule-based simulator to obtain labeled trajectories
       $\mathcal D_\mu$ (Algorithm~\ref{method:alg:rule-sim})
\State \textbf{Pretrain the individual prior}
\State Optimize AADM parameters $\theta$ on $\mathcal D_\mu$ using
       $\mathcal L_1$ in \eqref{method:eq:stage1-loss}; freeze $\theta$
\State \textbf{Learn macroscopic transfers}
\State Construct tile graph $G$, transition prior $p^0$, and AOI map $H$
\For{each OD Teacher training iteration}
 \State Initialize tile counts from a training scene
 \State Predict $p^\phi$, enforce departure capacity, and propagate tile counts
        using \eqref{method:eq:teacher-prob}--\eqref{method:eq:teacher-rollout}
 \State Aggregate counts with $H$ and update $\phi$ using
        $\mathcal L_T$ in \eqref{method:eq:teacher-embedding-learning}
\EndFor
\State Freeze the trained OD Teacher parameters $\phi$
\State \textbf{Distill transfers into agent decisions}
\State Initialize SIRN corrections to zero
\For{each initial or periodically refreshed training state $S_t$}
 \State Compute frozen AADM scores and OD Teacher probabilities $p^\phi$
 \State Convert $p^\phi$ to reachable flow targets $F^\star,p^\star$
        using \eqref{method:eq:edge-cap}--\eqref{method:eq:projection}
 \State Apply SIRN corrections to AADM scores and decode $\pi_\psi$
        using \eqref{method:eq:social} and \eqref{method:eq:aadm-policy}
 \State Aggregate $\pi_\psi$ into expected edge flows; update only $\psi$
        using \eqref{method:eq:expected-flow}--\eqref{method:eq:distill}
\EndFor
\State \textbf{Refine using executed outcomes}
\State Initialize PPO from the distilled policy; collect joint rollouts,
       compute AOI rewards, and update SIRN (Algorithm~\ref{method:alg:ppo})
\State Select SIRN by executed validation MAE in \eqref{method:eq:ppo-selection}
\State \textbf{Predict from a new origin}
\State Initialize $S_0$ and the demand schedule known at that origin
\For{each future decision step $t$}
 \State Compute AADM scores and OD Teacher features from the current state
 \State Apply SIRN, sample all agents' actions, and execute
        $\mathcal T_{\mathcal E}$ with $B_t$ to obtain the next state
 \State Append executed states and events to $\mathscr H$
\EndFor
\State \Return $\mathscr H$ and its task-specific measures
       (Section~\ref{problem:sec:observation})
\end{algorithmic}
\end{algorithm}
\FloatBarrier

\section{Deployment report: operational workflows}
\label{sec:deployment}

Deployment reuses the trained agent policy to predict how a scene evolves
under a specified demand schedule and spatial configuration. The operational
inputs are the current map, observed agent states, and demand known at the
prediction origin. A simulation history then supplies the measurements defined
in Section~\ref{problem:sec:observation}. We use this interface for routine
forecasting, spatial-change assessment, and incident response, in increasing
order of decision complexity.

\subsection{Routine crowd forecasting}
At each forecast origin, the latest observations initialize agent positions
and recent histories. The simulator advances their decisions under the current
map and scheduled arrivals. AOI headcounts and other requested measures are
read from the resulting history at specified future times. Updating the
forecast starts a new rollout from the latest observed scene; within each
rollout, future states follow the predicted actions. This is the routine
forecasting workflow evaluated in the following sections.

\subsection{Assessing spatial changes}
\label{deploy:sec:spatial}
\begin{figure}[htbp]
\centering
\includegraphics[width=0.84\linewidth]{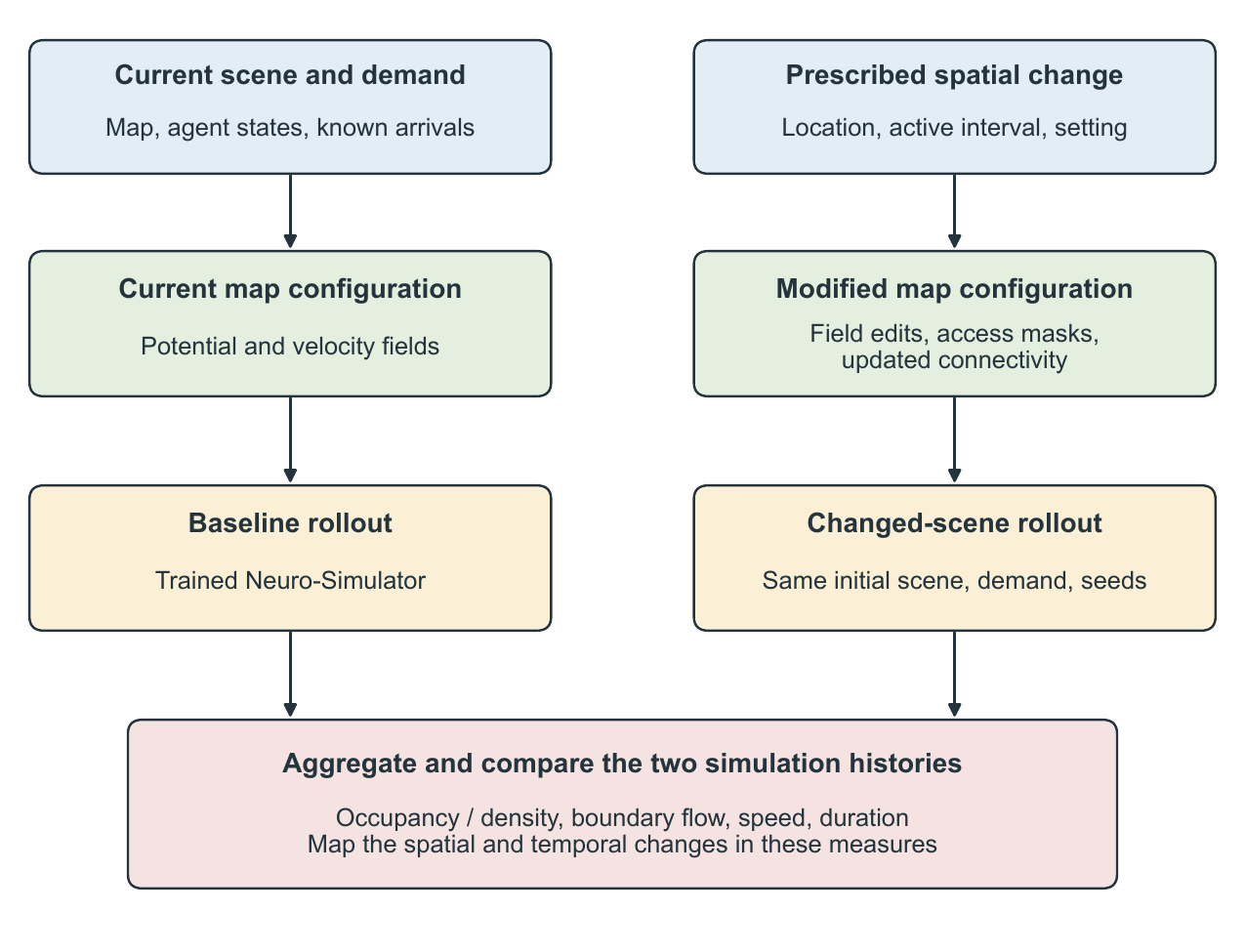}
\caption{Spatial-change assessment. A prescribed change is mapped to timed
spatial edits and effective potential/velocity-field changes. Paired rollouts
of the current and modified maps yield directly comparable measurements.}
\label{deploy:fig:spatial}
\end{figure}

Figure~\ref{deploy:fig:spatial} shows how measures modify the scene.
Using the destination potential $U_{d,\tau}(c)$ from
Equation~\eqref{method:eq:rule-sim-fields} and denoting local velocity-field
entries by $\mathcal V(c)$, their effective representations are:
\begin{itemize}
 \item \textbf{Road closure}: set $U_{d,\tau}(c)=+\infty$ in the closed
 area and recompute routes around it.
 \item \textbf{One-way passage}: reject reverse moves using a directional
 constraint, equivalent to an infinite reverse-motion barrier in $\mathcal V(c)$.
 \item \textbf{FIFO queue}: restrict each agent to positions behind its
 predecessor and decrease $U_{d,\tau}(c)$ toward the queue head.
 \item \textbf{Serpentine queue}: fold the FIFO path and add signed-infinite
 lateral entries to $\mathcal V(c)$ to prevent shortcuts between folds.
 \item \textbf{Parallel-queue configuration}: set the random-walk probability
 $\varepsilon_i=0$ inside the controlled region, so the existing potential
 field guides candidate preselection.
\end{itemize}

The original and modified configurations are rolled out from the same initial
scene with the same external demand and paired random seeds~\cite{glasserman1992}. Each history
is aggregated into AOI occupancy and density, boundary flow, walking speed,
and time-based measures. Their differences reveal where a change redistributes
agents and whether it shifts congestion to another region. These field-based
representations are effective approximations of the measures; the map rules
continue to determine which actions can actually be executed.

\FloatBarrier

\subsection{Incident response through simulation of candidate plans}
\label{deploy:sec:incident}
\begin{figure}[htbp]
\centering
\includegraphics[width=0.84\linewidth]{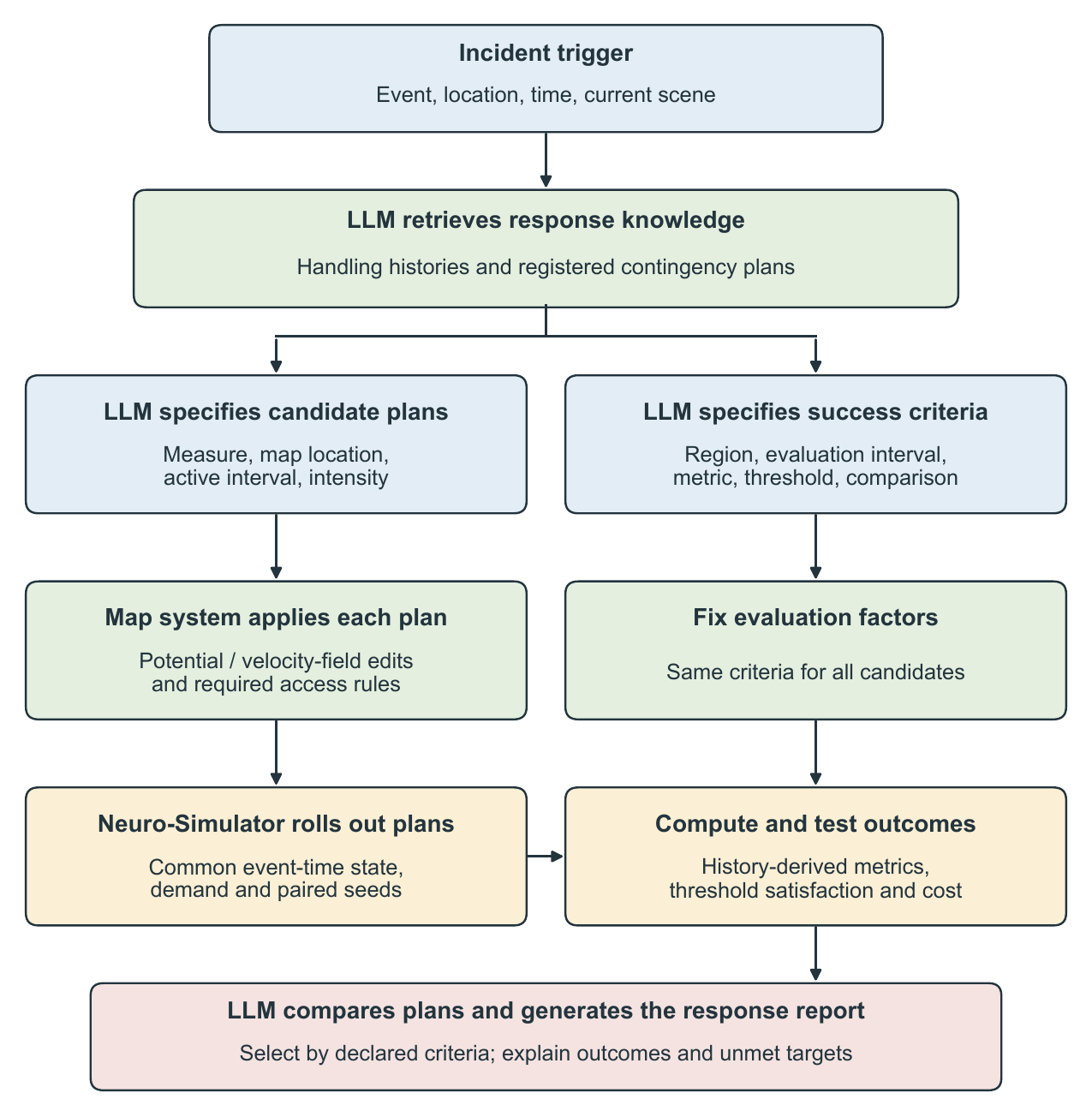}
\caption{Incident-response workflow. Retrieval informs both candidate
interventions and explicit success criteria. The simulator evaluates each
candidate, and the LLM compares the computed outcomes to select a plan and
produce its report.}
\label{deploy:fig:incident}
\end{figure}

An incident initiates the workflow in Figure~\ref{deploy:fig:incident}.
The workflow uses retrieval-augmented generation~\cite{lewis2020}.
A large language model (LLM) retrieves relevant handling histories and
registered contingency plans using the event description, affected locations,
and current scene. It converts the retrieved measures into candidate response
plans expressed in the simulator's map coordinates and clock time.

Each candidate $m$ contains intervention factors
\[
 \mathcal I_m=\{(a_j,\Omega_j,I_j,\eta_j)\}_j,
\]
where $a_j$ specifies the measure, $\Omega_j$ its spatial extent, $I_j$ its
active time interval, and $\eta_j$ its setting or intensity. The map system
translates these factors into potential- and velocity-field edits through the
same interface as Section~\ref{deploy:sec:spatial}. It also updates the access
rules and connectivity required by each measure. This spatial-change workflow
forms the simulation core of incident response.

The LLM also constructs evaluation factors that specify what counts as
successful handling:
\[
 \mathcal C=\{(\Omega_\ell,I_\ell,q_\ell,\bowtie_\ell,b_\ell)\}_\ell.
\]
Here $\Omega_\ell$ is the evaluation region, $I_\ell$ the evaluation interval,
$q_\ell$ the requested measure, $\bowtie_\ell\in\{\leq,\geq\}$ the comparison
operator, and $b_\ell$ the target threshold. The simulator computes
$q_\ell(\mathscr H^m;\Omega_\ell,I_\ell)$ from candidate $m$'s history;
the criterion is satisfied when this value obeys
$q_\ell(\mathscr H^m;\Omega_\ell,I_\ell)\bowtie_\ell b_\ell$.
These criteria are fixed before comparing candidates.

Every plan is simulated from the event-time scene under the same demand and
matched rollout conditions. The LLM receives the computed measurements,
criterion satisfaction, and costs for all candidates. It compares feasible
plans using the declared evaluation factors and the plan-comparison objective
in Equation~\eqref{problem:eq:task-composition}, selects the best-performing
candidate, and generates a report linking the recommendation to its measures,
locations, activation times, and predicted consequences. If every candidate
misses a required threshold, the report identifies the unmet criteria. This
workflow describes how deployment uses the model; the subsequent experiments
quantify routine forecasting accuracy.

\FloatBarrier


\section{Experiment: data and AOI-based forecasting}
The following experiments evaluate one observable of the shared crowd-evolution
model, namely instantaneous AOI occupancy. They assess macro-level fit, closed-loop
forecasting error, and optimization behavior under the archived operating
conditions.

\subsection{Forecasting task}
\label{exp:sec:forecasting-task}
Given information available at start of the window $t_0$, predict instantaneous
AOI counts at six future evaluation units, 5, 10, 15, 20, 25, and 30 minutes:
\begin{equation}
 \widehat{\mathbf y}_{t_0}
 =\big(\widehat y_{a,t_0+300h}\big)_{a\in\mathcal A,\ h=1,\ldots,6}.
 \label{eq:task}
\end{equation}
Here $a\in\mathcal A$ indexes the evaluated AOIs and $h=1,\ldots,6$
indexes the six forecast horizons.
Neuro-Simulator initializes agent states from pre-origin observations and
executes 360 consecutive five-second steps under the site map and the
schedule available at $t_0$. All methods issue forecasts from the same
window origin for the same six evaluation times. They receive no new
observed counts or coordinates during the window. Within-window AOI counts
provide the targets for the corresponding training, validation, or test
partition. Section~\ref{exp:sec:data-and-baselines} describes the
model-specific input representations.

\paragraph{Why evaluate macroscopic measurements?}
Operational questions such as whether a platform will reach capacity, how
many pedestrians will cross a passage, or how long a queue will last
are answered by measurements of collective behavior at specified locations
and times.

Neuro-Simulator uses probabilistic trajectories as intermediate
realizations of how the crowd moves under a given map, demand, and
initial state. The relevant endpoint for a forecast is agreement
between the simulated measurement and its held-out field counterpart.
Here that measurement is AOI occupancy, the available aligned
macroscopic target. Each additional observable requires field data
for that quantity. Separate evidence, such as directional crossings or
held-out tracks, can test specific claims about microscopic behavior.

\subsection{Simulation environment}
\label{exp:sec:environment}
\begin{figure}[p]
\centering
\includegraphics[width=\linewidth,height=0.84\textheight,keepaspectratio]{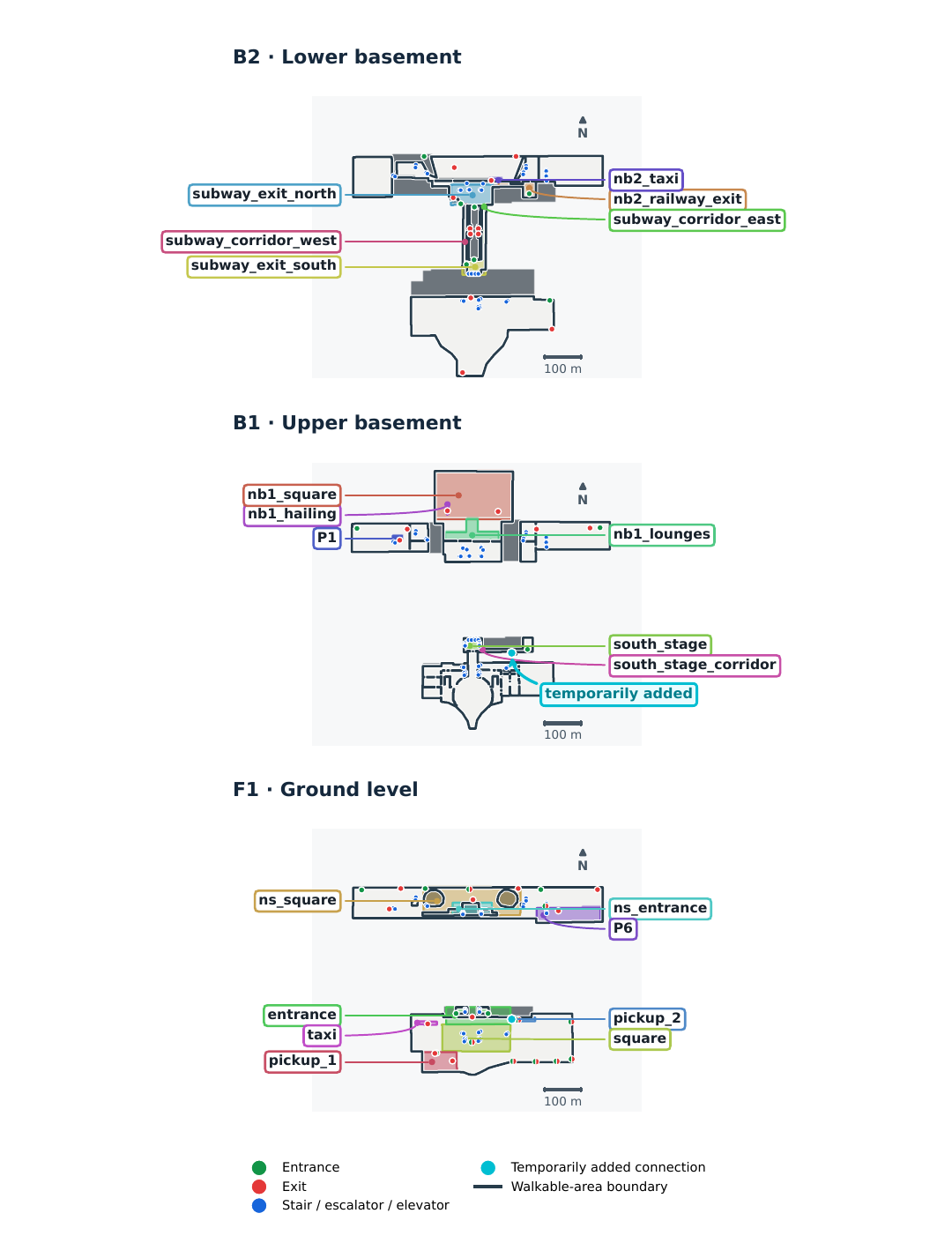}
\caption{The three-level simulation environment and the AOIs evaluated
in the experiments. Colored regions show AOI masks; dark outlines show
walkable-area boundaries, including internal obstacles. Green, red, and
blue points indicate entrances, exits, and vertical-connection endpoints,
respectively. A shared entrance and exit is shown by a split green/red
point. Cyan highlights the temporarily added stair connection between
B1 and F1 beside \texttt{south\_stage\_corridor}.}
\label{fig:simulation-environment}
\end{figure}

Figure~\ref{fig:simulation-environment} shows the three simulated levels,
B2, B1, and F1. The 20 AOIs reported in the main evaluation comprise six
on B2, six on B1, and eight on F1. Colored masks identify their spatial
extent; dark outlines delimit the cells through which agents can move.
Entrances, exits, and vertical connections specify where agents enter,
leave, or change levels during a rollout. 
The stair connection adjacent
to the southern boundary of \texttt{south\_stage\_corridor} links B1 and
F1. Its endpoints are highlighted in cyan, with the label
\textit{temporarily added} beside the B1 endpoint. The connection opened
in 2026. Section~\ref{exp:sec:connection-transfer} examines how the models
perform with the connection closed.

\FloatBarrier

\subsection{Data, baselines, and evaluation support}
\label{exp:sec:data-and-baselines}

\paragraph{Data source}
The entire experiment is done at a railway station, with the following raw data sources:
\begin{itemize}
	\item Crowd schedule: The scheduled arrival time and number of tickets for each train
	\item Person detection data: Images from over 130 cameras with 15-seconds sampling interval
	\item Person tracking data: Images from over 130 cameras with 0.2-seconds sampling interval, decoded and further processed as short trajectory fragments
\end{itemize}
Visual data is processed to heatmap or trajectories using YOLO 26, with accuracy 97.09\%, recall 90.78\% and mAP50 95.55\% .

\paragraph{Chronological partition of subdatasets}
Table~\ref{tab:split} specifies the chronological partition for train, validation and test set in the experiment. Except for the generalization test in sec~\ref{exp:sec:connection-transfer}, all experiments are carried out under the same dataset partitioning strategy with data from 2026.

The main partitions use non-overlapping 30-minute windows, each with six
evaluation units five minutes apart. Where a count is available, it
serves as a training target, a validation target, or a test label,
according to the partition. The transfer test uses five-minute forecasts
as described in Section~\ref{exp:sec:connection-transfer}.

\begin{table}[htbp]\centering\small
\caption{Data partitions and evaluation units. The main task counts
candidate half-hour windows. A valid unit is an origin--horizon pair
with an observed count in at least one evaluated AOI in the forecast archive. The transfer test counts five-minute evaluation
units and uses the frozen October~2026 trained models.}\label{tab:split}
\begin{tabular}{>{\raggedright\arraybackslash}p{19mm}p{59mm}p{23mm}p{41mm}}\toprule
Partition & Period & Windows & Evaluation units\\\midrule
Train & 2026 Oct.~20 12:30--Oct.~23 23:30 & 155 windows & 911 valid units\\
Validation & 2026 Oct.~24 00:30--23:30 & 45 windows & 266 valid units\\
Main test & 2026 Oct.~25 00:30--23:30 & 45 windows & 259 valid units\\\midrule
Transfer test & 2025 June~15 12:00--16:00 & 8 windows &48 valid units\\\bottomrule
\end{tabular}\end{table}

\paragraph{Information at the forecast origin.}
We compare 20 learned predictors and two historical rules
(Table~\ref{tab:baselines}). All learned predictors receive the same
133 features for each AOI and origin. The 101 historical and contextual
features include the latest valid count and its age, AOI identity, time
of day, and recent counts and means across areas. We summarize local
counts and observation coverage over 1, 5, 15, 30, 60, 180, and 300
minutes. The 24 schedule features record planned arrivals and departures
in twelve five-minute bins spanning the half hour before and after the
origin. For the eight
track features, we count distinct pedestrians observed in the preceding
15 and 120 seconds, assigning each to the floor of their last observation.
We include counts for each of the three floors and repeat the target
floor's counts. The simulator uses short tracks to initialize individual
states, admits scheduled arrivals, and executes movements on the map.

\paragraph{Fitting and selection.}
We fit feature transformations on training data and use validation
errors for model selection. We clip negative forecasts to zero. For ExtraTrees, XGBoost, MLP, and GRU, we compute each
metric separately for seeds 41, 42, and 43 and average the scores.
The sample standard deviation of pooled ExtraTrees MAE across fits is
0.03 people. We use one configuration for each remaining baseline.
Chronos-2 and Chronos-Bolt Small use supervised calibration. For each
AOI and horizon we regress the training residual on the 133 features and
all six frozen forecasts. Validation MAE selects a ridge penalty of 100
for both models from $\{10,30,100,300,1000,3000\}$.

\begin{table}[!htbp]\centering\small
\caption{Forecasting methods. Learned models use the common features in addition to their model-specific representations. The two rules use only past occupancy.}\label{tab:baselines}
\renewcommand{\arraystretch}{1.13}
\begin{tabular}{@{}>{\raggedright\arraybackslash}p{.24\linewidth}>{\raggedright\arraybackslash}p{.72\linewidth}@{}}
\toprule
Method & Configuration\\\midrule
Persistence and HA & Repeat the latest valid count or the mean of valid counts over the previous five hours, respectively.\\
Ridge and SVR~\cite{smola2004} & Separate predictors for each AOI and horizon. Ridge uses penalty 100. SVR uses a radial basis kernel, $C=10$ and $\epsilon=0.1$.\\
ExtraTrees~\cite{geurts2006} & One forest per AOI and horizon with 100 trees, minimum leaf size 3 and feature fraction 0.7.\\
Histogram gradient boosting~\cite{friedman2001} & Per AOI and horizon, 80 iterations, up to 15 leaves and $\ell_2$ penalty 10.\\
XGBoost & One model per horizon pooled over AOIs. We use 100 trees of depth at most 5 and learning rate 0.07.\\
MLP and GRU & Predict adjustments to the latest count. GRU also encodes 60 five-minute bins of counts and coverage. Validation macro MAE determines the stopping point.\\
LSTM~\cite{lstm1997} and Transformer~\cite{vaswani2017} & Concatenate the sequence representation, AOI embedding and projected features. A shared head predicts all six horizons.\\
Graph models & STGCN, DCRNN, GraphWaveNet and AGCRN~\cite{stgcn2018,dcrnn2018,gwn2019,agcrn2020} use 20 nodes. A learned branch adds a feature-dependent correction to the graph output.\\
Time-series models & Chronos-Bolt Small~\cite{chronos2024} and Chronos-2~\cite{chronos2} use 15-second count histories followed by supervised residual correction.\\
GPT-2 models & GPT4TS-FT~\cite{gpt4ts2023}, Time-LLM~\cite{timellm2024} and CALF-LoRA~\cite{calf2025,lora2022} learn a feature branch jointly with the forecasting adapter. Frozen GPT-2 and Random GPT-2 use a learned context token~\cite{radford2019}.\\
\bottomrule
\end{tabular}
\end{table}

We train the neural forecasters with AdamW~\cite{adamw2019}.
MLP, GRU, LSTM, Transformer, and graph models train for at most 100
epochs with patience 15. GPT-2 models train for at most 40 epochs with
patience 8 for the two context-token controls and 10 for the other three.
Except for MLP and GRU, we select neural checkpoints by validation
MAE pooled over observed counts. The evaluation assumes that scheduled ticket volumes
were available at forecast time. The data do not independently
document when schedules were published or whether upstream track
imputation used observations beyond the forecast origin.

Table~\ref{tab:baseline-taxonomy} groups the \NBaselines{} baselines into three families.
\begin{table}[htbp]\centering\small
\caption{Baseline families and methods in the main comparison.}
\label{tab:baseline-taxonomy}
\begin{tabular}{>{\raggedright\arraybackslash}p{35mm}>{\raggedright\arraybackslash}p{116mm}}\toprule
Family & Methods\\\midrule
Naive & Persistence, HA (past 5h).\\
Spatiotemporal machine learning & Ridge, SVR, ExtraTrees, XGBoost,
histogram gradient boosting, MLP, GRU, LSTM, Transformer, STGCN, DCRNN,
Graph WaveNet, AGCRN, Chronos-Bolt Small~\cite{chronos2024}, Chronos-2~\cite{chronos2}.\\
LLM-based & GPT4TS-FT~\cite{gpt4ts2023}, Time-LLM~\cite{timellm2024} with a GPT-2 backbone in our evaluation, CALF~\cite{calf2025} with LoRA~\cite{lora2022}, and frozen and random GPT-2 adapters~\cite{radford2019}.\\\bottomrule
\end{tabular}\end{table}
The Chronos-Bolt Small checkpoint is \texttt{amazon/chronos-bolt-small}
(\url{https://huggingface.co/amazon/chronos-bolt-small}).

\paragraph{Observation coverage and common support.}
Let $m_{o,h,a}$ denote validity at the exact evaluation unit. Evaluation retains common
entries with a label and finite predictions. 
The main common support contains 20 evaluated AOIs and 3,968 AOI observations across evaluation units. Excluded or unevaluated regions are P15, P5, nb1\_\allowbreak taxi, subway. Valid observation counts at the six evaluation-unit offsets are 640, 693, 645, 677, 681, 632. Missing labels are not zero counts and never receive artificial zero error.
Figure~\ref{fig:coverage} shows how label availability varies across AOIs
and forecast horizons, motivating evaluation on shared valid AOI observations at evaluation units.

\statfigure{\FigCoveragePage}{Test support coverage. Each cell counts windows with
a valid label for that AOI and evaluation unit, out of 45. Coverage varies by horizon.}{fig:coverage}

\subsection{Evaluation metrics}
\label{exp:sec:metrics}
Let $\mathcal I$ be the evaluated AOI observations at evaluation units, $y_j$ the observed count,
$\widehat y_j$ the prediction, and $e_j=\widehat y_j-y_j$. We report
\begin{align}
\MAE&=\frac1{|\mathcal I|}\sum_{j\in\mathcal I}|e_j|,&
\RMSE&=\sqrt{\frac1{|\mathcal I|}\sum_{j\in\mathcal I}e_j^2},&
\mathrm{Bias}&=\frac1{|\mathcal I|}\sum_{j\in\mathcal I}e_j,\label{eq:metrics}\\
\MAE_{\mathrm{macro}}&=\frac1{|\mathcal A_{\mathrm{valid}}|}
 \sum_{a\in\mathcal A_{\mathrm{valid}}}\MAE_a,&
\mathrm{WAPE}&=100\frac{\sum_{j\in\mathcal I}|e_j|}{\sum_{j\in\mathcal I}y_j}.
\label{eq:macro}
\end{align}
Here $\mathcal A_{\mathrm{valid}}$ contains evaluated AOIs and $\MAE_a$ is
the MAE for AOI $a$. Median AE, P90 AE, and P99 AE are the empirical
0.5, 0.9, and 0.99 quantiles of $\{|e_j|:j\in\mathcal I\}$.
For $\mathcal I_+=\{j\in\mathcal I:y_j>0\}$ and
$\mathcal I_0=\{j\in\mathcal I:y_j=0\}$, define
\[
 \mathrm{MAPE}_{y>0}=\frac{100}{|\mathcal I_+|}
       \sum_{j\in\mathcal I_+}\frac{|e_j|}{y_j},\qquad
 \MAE_{y=0}=\frac1{|\mathcal I_0|}\sum_{j\in\mathcal I_0}|e_j|.
\]
High-count MAPE retains AOI observations at evaluation units above the empirical
$(1-k/100)$-quantile $Q_{1-k/100}$ of observed counts, for $k\in\{10,20,30,40\}$:
\begin{equation}
\begin{aligned}
q_k&=Q_{1-k/100}\big(\{y_j:j\in\mathcal I\}\big),\\
\mathcal I_k&=\{j\in\mathcal I:y_j>q_k,\ y_j>0\},\\
\mathrm{MAPE}_{\mathrm{top}\,k\%}
 &=\frac{100}{|\mathcal I_k|}\sum_{j\in\mathcal I_k}\frac{|e_j|}{y_j}.
\end{aligned}\label{eq:topk}
\end{equation}
We use positive-count MAPE because pointwise percentage errors are
undefined at zero~\cite{hyndman2006}. Subset means require nonempty sets.
WAPE~\cite{kolassa2007} requires a positive total count.

\subsection{Overall accuracy}
We find that Neuro-Simulator achieves the lowest error on all seven
measures (Table~\ref{tab:overall} and Figure~\ref{fig:overall}).
The strongest baseline by pooled MAE is ExtraTrees. Neuro-Simulator
reduces MAE by \ExtraTreesReduction{}, from \MainExtraTreesMAE{} to \MainOursMAE{}
people, and RMSE by 24.71\%, from \MainExtraTreesRMSE{} to \MainOursRMSE{}.
We compute relative reductions from unrounded scores. Giving each AOI
equal weight yields a macro MAE of 10.69 for Neuro-Simulator and 14.46
for ExtraTrees. The comparison measures system-level accuracy. The
predictors and simulator differ in the resolution of their initial
states and in how they represent movement.

\begin{table}[!htbp]
\centering
\caption{Occupancy errors on 3,968 observations. MAE, RMSE, and macro MAE are in people. T$k$ gives MAPE (\%) for counts above the $(100-k)$th percentile. Bold marks the lowest error and underlining the best baseline in each column. The last two rows are history-only rules.}
\label{tab:overall}
\footnotesize
\setlength{\tabcolsep}{4.0pt}
\renewcommand{\arraystretch}{1.07}
\begin{tabular}{@{}lrrrrrrr@{}}
\toprule
Model & MAE & RMSE & Macro MAE & T10 & T20 & T30 & T40 \\
\midrule
Neuro-Simulator & \textbf{9.99} & \textbf{21.87} & \textbf{10.69} & \textbf{19.85} & \textbf{20.23} & \textbf{20.73} & \textbf{21.85} \\
\midrule
ExtraTrees & \underline{13.43} & \underline{29.05} & \underline{14.46} & 24.16 & \underline{27.11} & \underline{27.88} & 29.56 \\
Chronos-2 & 13.71 & 30.21 & 14.81 & 24.42 & 27.38 & 28.00 & \underline{29.29} \\
Ridge & 13.98 & 30.66 & 15.03 & 24.31 & 27.41 & 28.67 & 30.74 \\
Chronos-Bolt Small & 13.99 & 30.13 & 15.00 & 24.72 & 28.30 & 28.88 & 30.23 \\
AGCRN & 14.21 & 31.42 & 15.22 & 25.67 & 27.82 & 29.41 & 30.89 \\
Random GPT-2 & 14.27 & 30.54 & 15.27 & \underline{23.79} & 27.18 & 29.39 & 31.90 \\
Transformer & 14.38 & 30.62 & 15.33 & 24.57 & 28.32 & 29.98 & 32.51 \\
Hist. gradient boost. & 14.42 & 30.76 & 15.50 & 25.40 & 28.94 & 30.30 & 32.25 \\
MLP & 14.46 & 31.25 & 15.40 & 25.11 & 28.92 & 30.41 & 32.65 \\
XGBoost & 14.47 & 30.64 & 15.54 & 25.17 & 27.40 & 28.39 & 30.65 \\
LSTM & 14.51 & 30.82 & 15.55 & 24.34 & 27.53 & 29.72 & 32.24 \\
GraphWaveNet & 14.55 & 31.77 & 15.59 & 25.32 & 28.78 & 30.37 & 32.59 \\
GRU & 14.57 & 31.32 & 15.49 & 24.92 & 28.69 & 30.53 & 33.01 \\
GPT4TS-FT & 14.73 & 30.63 & 15.70 & 23.82 & 27.60 & 30.20 & 33.81 \\
SVR & 14.90 & 31.92 & 15.96 & 23.86 & 28.38 & 31.34 & 34.24 \\
DCRNN & 14.92 & 31.92 & 15.97 & 25.13 & 28.41 & 30.80 & 33.50 \\
Frozen GPT-2 & 14.94 & 31.70 & 15.98 & 24.22 & 28.25 & 31.22 & 34.59 \\
STGCN & 15.09 & 31.96 & 16.20 & 25.68 & 28.94 & 30.65 & 32.49 \\
Time-LLM (GPT-2) & 15.41 & 31.77 & 16.31 & 24.15 & 28.19 & 31.82 & 36.04 \\
CALF-LoRA & 15.42 & 30.97 & 16.32 & 24.01 & 28.36 & 31.50 & 35.50 \\
\midrule
Persistence & 18.19 & 43.11 & 19.82 & 33.21 & 37.05 & 37.21 & 39.86 \\
HA (past 5h) & 21.12 & 42.87 & 22.51 & 35.39 & 38.82 & 40.19 & 45.92 \\
\bottomrule
\end{tabular}
\end{table}

\paragraph{High occupancy.}
For the top 10\%, 20\%, 30\%, and 40\% of counts, the respective
thresholds are 117.3, 60, 41, and 28 people. Strict thresholds retain
397, 780, 1,179, and 1,556 observations. We use these quantiles only
for evaluation. On the 397 busiest observations, Neuro-Simulator
achieves 19.85\% MAPE. Random GPT-2 has the lowest baseline MAPE
at 23.79\%, closely followed by GPT4TS-FT at 23.82\%. This small
difference between single fits provides little evidence for a
pretraining advantage in either direction. ExtraTrees leads the
baselines on the top 20\% and 30\% subsets, and Chronos-2 leads
on the top 40\% subset with 29.29\% MAPE.

\statfigure{\FigOverallPage}{Models ordered by pooled MAE. Orange
identifies the best baseline for each metric. In the right panel
darker shading indicates larger percentage errors.}{fig:overall}

\begin{figure}[!htbp]\centering
\includegraphics[width=\linewidth,page=\FigBaselineGroupsPage]{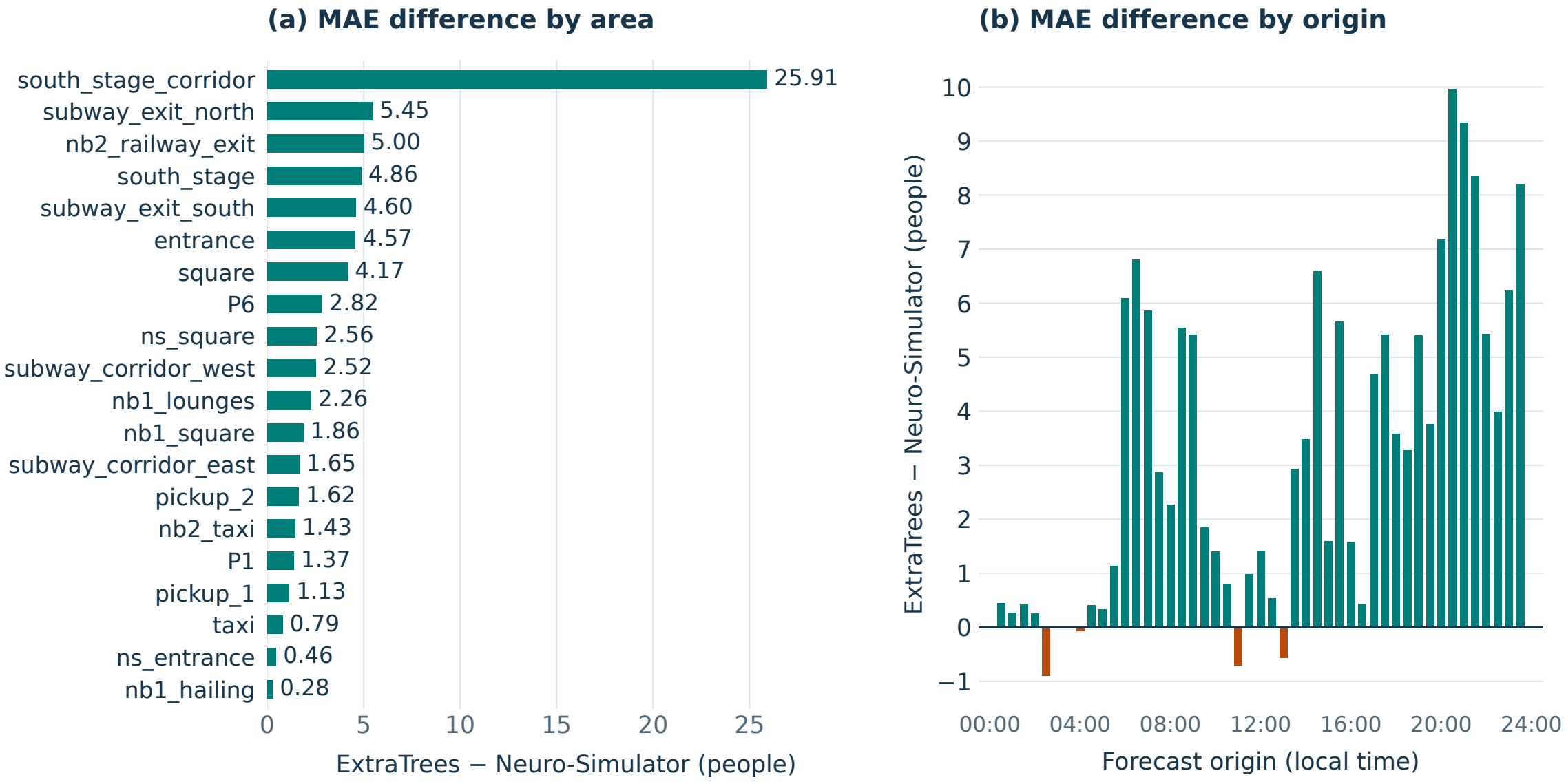}
\caption{MAE of ExtraTrees minus MAE of Neuro-Simulator, grouped by area (left) and by forecast origin (right). Positive differences favor the simulator. The four negative differences are shown in orange. Each bar uses all available horizons in its group.}\label{fig:paired}
\end{figure}

\paragraph{Variation across areas and forecast origins.}
We find lower MAE for Neuro-Simulator than for ExtraTrees in each
of the 20 AOIs and at 41 of the 45 origins (Figure~\ref{fig:paired}).
The largest difference occurs in the south corridor, where MAE falls
from 79.60 to 53.69 people. Excluding this area leaves 3,829 observations.
On those observations, MAE is 8.41 for Neuro-Simulator and 11.03 for
ExtraTrees. Thus the corridor alone does not account for the pooled difference.

We assess within-day variation by resampling the 45 ordered origins
in circular blocks of four consecutive origins. Each replicate uses the
same blocks for both methods, retains the first 45 sampled origins, and
pools errors over all their valid labels. Across 5,000 replicates, the
2.5th and 97.5th percentiles of the MAE difference are 2.14 and 4.78
people. This interval describes variation within the test day conditional
on the fitted models and the selected comparator. It does not measure
variation across days or stations.
\FloatBarrier
\subsection{Multi-step forecasting and temporal stability}
Each method issues six forecasts at the same origin without further
observations. We find the lowest MAE for Neuro-Simulator at every
horizon (Table~\ref{tab:multistep-current}). Chronos-2 leads the
baselines at 10 minutes with an MAE of 13.505 people. ExtraTrees leads
at the other five horizons. At 30 minutes the simulator achieves
10.86 compared with 14.15 for ExtraTrees.

The MAE difference between 30 and 5 minutes is 1.08 people for the
simulator and 1.53 for ExtraTrees. Seven baselines have a smaller
endpoint increase than the simulator. For example, CALF-LoRA falls
from 15.95 to 15.09, yet has higher error at both endpoints.
Figure~\ref{fig:horizons} separates absolute error, signed error,
and proportional error during high occupancy.
\begin{table}[!htbp]
\centering
\caption{MAE in people by horizon. Bold and underlining indicate the lowest overall and baseline MAE at each horizon. $\Delta$ is the 30-minute MAE minus the 5-minute MAE. Relative change uses the 5-minute MAE as its denominator.}
\label{tab:multistep-current}
\footnotesize
\setlength{\tabcolsep}{4.0pt}
\renewcommand{\arraystretch}{1.07}
\begin{tabular}{@{}lrrrrrrrr@{}}
\toprule
Model & 5 min & 10 min & 15 min & 20 min & 25 min & 30 min & $\Delta$ & Change (\%) \\
\midrule
Neuro-Simulator & \textbf{9.78} & \textbf{10.71} & \textbf{8.88} & \textbf{9.77} & \textbf{9.94} & \textbf{10.86} & 1.08 & 11.04 \\
\midrule
ExtraTrees & \underline{12.62} & 13.89 & \underline{12.52} & \underline{14.22} & \underline{13.13} & \underline{14.15} & 1.53 & 12.11 \\
Chronos-2 & 12.72 & \underline{13.505} & 12.61 & 14.84 & 13.86 & 14.71 & 1.99 & 15.61 \\
Ridge & 13.16 & 13.95 & 13.23 & 14.98 & 14.02 & 14.51 & 1.35 & 10.27 \\
Chronos-Bolt Small & 13.18 & 13.73 & 13.38 & 14.91 & 14.44 & 14.22 & 1.04 & 7.87 \\
AGCRN & 13.56 & 14.44 & 13.09 & 15.59 & 13.13 & 15.44 & 1.88 & 13.84 \\
Random GPT-2 & 13.07 & 14.55 & 13.31 & 15.41 & 14.14 & 15.10 & 2.03 & 15.54 \\
Transformer & 13.95 & 13.513 & 13.61 & 17.08 & 13.45 & 14.65 & 0.70 & 4.98 \\
Hist. gradient boost. & 13.82 & 14.46 & 13.33 & 15.22 & 14.41 & 15.25 & 1.43 & 10.36 \\
MLP & 13.86 & 13.67 & 13.54 & 16.13 & 13.83 & 15.77 & 1.91 & 13.76 \\
XGBoost & 12.71 & 14.03 & 14.12 & 15.62 & 15.08 & 15.20 & 2.49 & 19.57 \\
LSTM & 14.12 & 13.74 & 13.87 & 15.75 & 13.96 & 15.62 & 1.50 & 10.62 \\
GraphWaveNet & 13.57 & 14.06 & 13.45 & 16.74 & 14.35 & 15.09 & 1.52 & 11.22 \\
GRU & 13.77 & 13.84 & 13.84 & 16.56 & 14.06 & 15.33 & 1.56 & 11.29 \\
GPT4TS-FT & 13.58 & 13.74 & 14.09 & 17.28 & 14.23 & 15.45 & 1.86 & 13.71 \\
SVR & 14.70 & 15.02 & 13.86 & 16.18 & 14.49 & 15.13 & 0.43 & 2.90 \\
DCRNN & 14.76 & 14.37 & 13.59 & 16.40 & 14.67 & 15.74 & 0.98 & 6.63 \\
Frozen GPT-2 & 13.69 & 14.85 & 14.73 & 16.15 & 14.54 & 15.64 & 1.95 & 14.27 \\
STGCN & 13.85 & 14.68 & 14.61 & 16.10 & 14.94 & 16.35 & 2.50 & 18.06 \\
Time-LLM (GPT-2) & 14.74 & 14.29 & 14.63 & 18.83 & 14.62 & 15.32 & 0.58 & 3.90 \\
CALF-LoRA & 15.95 & 14.71 & 14.65 & 17.20 & 14.92 & 15.09 & -0.86 & -5.39 \\
\midrule
Persistence & 15.35 & 18.85 & 17.25 & 18.91 & 19.42 & 19.19 & 3.85 & 25.06 \\
HA (past 5h) & 20.38 & 20.49 & 21.00 & 22.10 & 21.32 & 21.40 & 1.02 & 5.02 \\
\bottomrule
\end{tabular}
\end{table}

\statfigure{\FigHorizonsPage}{Occupancy errors at each forecast horizon.
Signed error is predicted minus observed occupancy. The top 40\% threshold
is computed separately at each horizon.}{fig:horizons}

\begin{figure}[!htbp]\centering
\includegraphics[width=\linewidth,page=\FigMultistepCurrentPage]{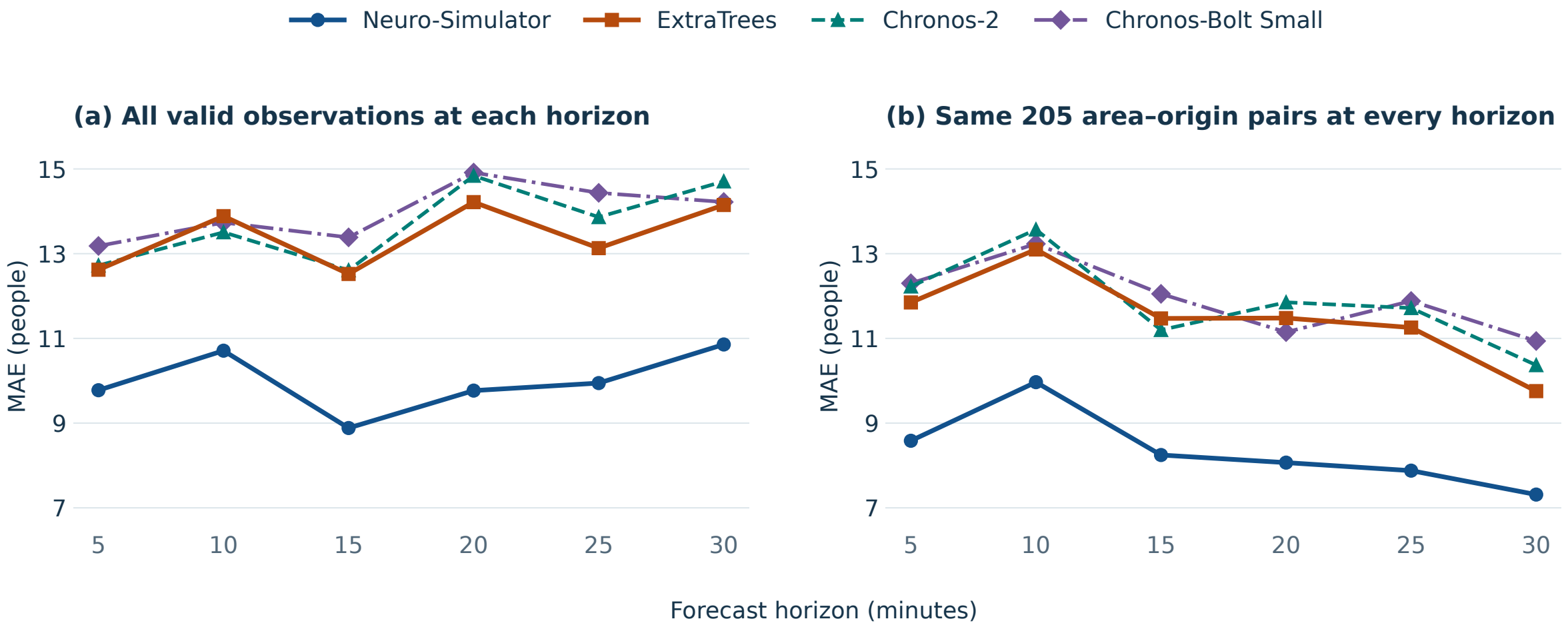}
\caption{Occupancy MAE using all valid labels at each horizon (left) and holding the set of area--origin pairs fixed across horizons (right). The panels share a vertical scale. The same four models appear in both panels.}\label{fig:fixed-support}
\end{figure}

\paragraph{Sensitivity to observation coverage.}
We repeat the horizon comparison on the 205 AOI--origin pairs
with observed counts at all six horizons. This subset contains 1,230
observations from 20 AOIs and 34 origins. Neuro-Simulator has the lowest
MAE at every horizon and a pooled MAE of 8.34 people, compared with
11.48 for ExtraTrees (Figure~\ref{fig:fixed-support}). The simulator's
MAE falls from 8.58 to 7.31 between 5 and 30 minutes on this subset,
whereas it rises from 9.78 to 10.86 on all available labels.
Thus the ranking persists when coverage is held fixed, but the
direction of the endpoint change depends on which observations enter
the comparison. Complete observations may overrepresent particular
times or areas.
\FloatBarrier

\subsection{Generalization across map configurations}
\label{exp:sec:connection-transfer}
The cross-floor connection marked as \textit{temporarily added} in
Figure~\ref{fig:simulation-environment} opened in 2026, providing a shortcut
from \texttt{south\_\allowbreak stage\_\allowbreak corridor} on B1 to
\texttt{pickup\_2} on F1. We evaluate the models trained on October~2026 data
on June~15, 2025, 12:00--16:00, when this connection was closed
(Table~\ref{tab:split}). Both models retain their trained parameters.
Neuro-Simulator uses the map with the connection closed. The available
records do not specify whether ExtraTrees received a closure-specific
feature. At each of the
48 evaluation units, both models predict occupancy five minutes ahead in the
two AOIs, giving 96 paired AOI observations. MAE uses all observations.
MAPE follows the positive-count definition $\mathrm{MAPE}_{y>0}$ in
Section~\ref{exp:sec:metrics}, retaining 44 corridor observations and all
48 pickup observations.

\begin{table}[htbp]\centering
\caption{Five-minute forecasts on the closed-connection test of June 15, 2025. Both methods retain their October 2026 trained weights. MAE uses all AOI observations across evaluation units; MAPE uses positive observed counts. $n_+$ is the number used for MAPE.}
\label{tab:connection-generalization}
\footnotesize\setlength{\tabcolsep}{4pt}
\begin{tabular}{lrrrrrr}\toprule
AOI & $n/n_+$ & \multicolumn{2}{c}{MAE (agents)} & \multicolumn{2}{c}{MAPE (\%)} & \multicolumn{1}{c}{MAE reduction} \\
& & Ours & ExtraTrees & Ours & ExtraTrees & (\%) \\\midrule
south\_stage\_corridor & 48/44 & 10.42 & 35.21 & 17.68 & 66.75 & 70.39 \\
pickup\_2 & 48/48 & 6.68 & 11.77 & 17.00 & 30.80 & 43.22 \\
\midrule
Pooled & 96/92 & 8.55 & 23.49 & 17.32 & 47.99 & 63.58 \\
\bottomrule\end{tabular}
\end{table}

\begin{figure}[htbp]\centering
\includegraphics[width=\linewidth]{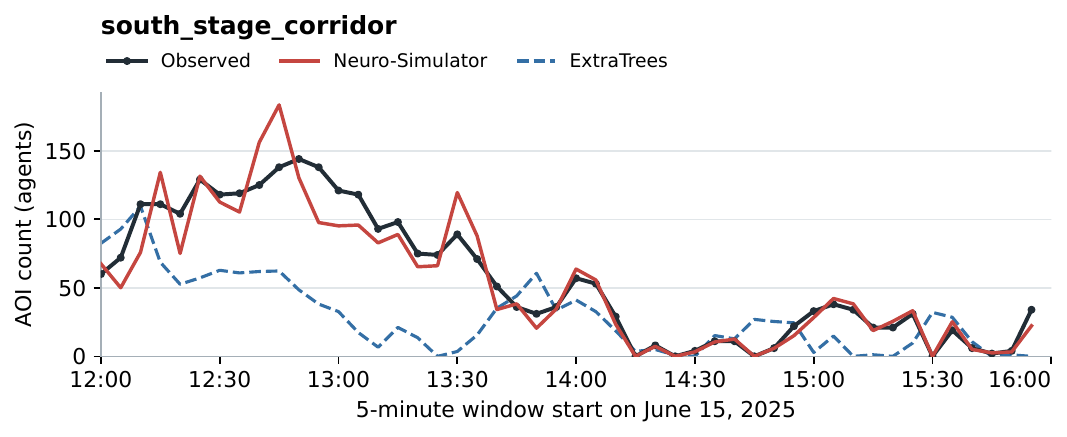}
\caption{Five-minute occupancy forecasts for \texttt{south\_\allowbreak stage\_\allowbreak corridor}
on June~15, 2025, with connection~106 closed. Both predictors retain their
October~2026 trained weights. The 48 evaluation units cover 12:00--16:00 and
are labeled by their five-minute window starting times.}
\label{fig:connection-corridor}
\end{figure}

\begin{figure}[htbp]\centering
\includegraphics[width=\linewidth]{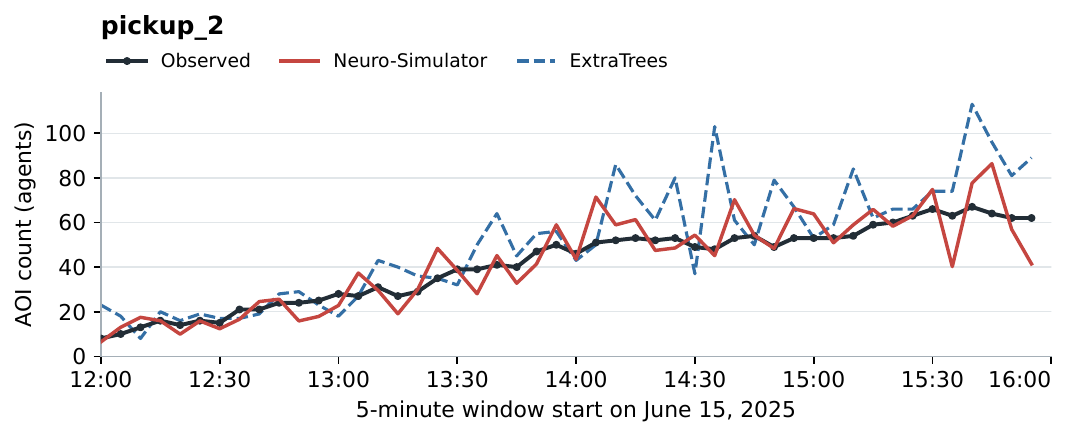}
\caption{The corresponding forecasts for \texttt{pickup\_2}. The closed
route requires agents to cross \texttt{south\_\allowbreak stage\_\allowbreak corridor} and use the
elevators at \texttt{south\_stage}, delaying their arrival relative to the
direct connection available in the training configuration.}
\label{fig:connection-pickup}
\end{figure}

Table~\ref{tab:connection-generalization} shows that Neuro-Simulator
achieves lower error in both affected AOIs. Figures~\ref{fig:connection-corridor}
and~\ref{fig:connection-pickup} reveal two characteristic errors in
ExtraTrees: persistent underprediction of corridor occupancy and a tendency
to predict the increase in pickup occupancy too early. Neuro-Simulator
more closely follows the observed occupancy under the connection-closed configuration.

The changed connection affects both route allocation and arrival timing.
Agents bound for \texttt{pickup\_2} enter from the eastern side of
\texttt{south\_\allowbreak stage\_\allowbreak corridor}. With the connection
open, they can reach the pickup area in 1--2 minutes while bypassing most
of the corridor. With it closed, all agents following this origin--destination
route must traverse the corridor and use the elevators at
\texttt{south\_stage} to reach F1, taking more than 10 minutes.
The closure therefore increases the fraction of incoming agents passing
through the corridor and delays their arrival at \texttt{pickup\_2}.
Both effects change the AOI counts observed five minutes ahead.

ExtraTrees was trained under the open configuration, in which a smaller
fraction of these agents traversed the corridor. Its corridor
underprediction and early pickup occupancy increase are consistent with
the route patterns of that configuration. A timing-sensitivity check
examines the latter interpretation.
On the same 46 pickup observations, shifting both predicted curves
10 minutes later reduces ExtraTrees MAE from 11.78 to 10.93 agents,
while increasing Neuro-Simulator MAE from 6.87 to 7.76 agents.
Neuro-Simulator is therefore better aligned with the observations at
the original timestamps.

These results show how the implemented simulator can reuse a learned
policy after updating the executable connectivity. Attributing the
comparative error gap specifically to the integration of map information
would require a control that gives both models equivalent information
about the closure.

\FloatBarrier

\subsection{Ablation study}
\label{exp:sec:ablation}
Table~\ref{tab:ablation-main} compares components and training stages of
Neuro-Simulator on the same AOI occupancy test set as
Tables~\ref{tab:overall} and~\ref{tab:multistep-current}.

\begin{table}[htbp]\centering
\caption{Ablation results under the same evaluation setting as Table~\ref{tab:overall}.
MAE is measured in agents on 3,968 AOI observations across evaluation units.
N/A denotes rollout failure. A dash denotes an unreported MAE.}
\label{tab:ablation-main}
\small\setlength{\tabcolsep}{6pt}\renewcommand{\arraystretch}{1.15}
\begin{tabular}{@{}p{0.69\linewidth}r@{}}\toprule
\textbf{Variant} & \textbf{MAE} \\\midrule
A0 Neuro-Simulator & 9.99 \\
\textbf{A1 AADM pretraining and action masking} & \\
\hspace*{1em}A1.1 No pretraining or action masking\newline
{\footnotesize Randomly initialized AADM with action masks disabled.} & N/A \\
\hspace*{1em}A1.2 No pretraining, action masking retained\newline
{\footnotesize Randomly initialized AADM with the standard action masks.} & --- \\
\addlinespace
\textbf{A2 OD Teacher} & \\
\hspace*{1em}A2.1 No flow distillation\newline
\hspace*{1em}{\footnotesize Retain OD Teacher features in SIRN and start PPO directly.} & 19.98 \\
\hspace*{1em}A2.2 No OD Teacher input for SIRN\newline
\hspace*{1em}{\footnotesize Use the OD Teacher only to provide flow distillation targets.} & 13.32 \\
\addlinespace
\textbf{A3 SIRN} & \\
\hspace*{1em}A3.1 No OD Teacher and no SIRN\newline
\hspace*{1em}{\footnotesize Use the pretrained AADM policy directly for simulation.} & 26.01 \\
\hspace*{1em}A3.2 Fine-tuned AADM\newline
\hspace*{1em}{\footnotesize Remove SIRN and update AADM with flow distillation followed by PPO.} & 18.81 \\
\hspace*{1em}A3.3 No neighbor interaction in SIRN & 14.55 \\
\addlinespace
A4 Without PPO refinement & 17.74 \\
A5 Only rule-based simulator & 25.62 \\
\bottomrule\end{tabular}
\end{table}

\paragraph{Action feasibility and goal-directed behavior.}
Both A1 variants retain the AADM architecture and initialize its
parameters randomly. With action masks also disabled (A1.1), agents
proposed floor changes away from stairs, moves into walls, and entry
into areas already at capacity. These proposals prevented an evaluable
rollout. In this configuration, downstream training alone did not
establish a policy that reliably proposed feasible actions.

With masks retained (A1.2), training loss fluctuated without clear
convergence in the observed run. We observed an agent repeatedly
retracing its steps. Such reversals can be legal at every step and
leave both tile populations and AOI counts unchanged when they occur
within a tile. The aggregate targets then provide little guidance about
which direction advances the trip. One possible explanation is that
the untrained AADM failed to use destination potentials effectively.
This ablation removes all AADM pretraining, so it cannot isolate the
role of destination guidance. We report A1.2 as a qualitative observation.

\paragraph{OD Teacher and staged training.}
Starting PPO directly from the AADM prior with OD Teacher inputs (A2.1)
produced evaluable forecasts with an MAE of 19.98. With the same Teacher
inputs, distilling reachable flows before PPO reduced MAE to 9.99 (A0),
a 50.0\% reduction relative to A2.1. Using the Teacher only to supply
distillation targets (A2.2) gave an MAE of 13.32, which shows the benefit
of also providing Teacher features to SIRN in the tested configuration.
Stopping after distillation (A4) gave an MAE of 17.74. Refining the policy
with PPO on executed rollouts reduced this error by 43.69\% (A0).

\paragraph{Residual policy and neighbor interactions.}
The frozen AADM policy (A3.1) and the rule-based simulator (A5) achieved
similar occupancy MAE (26.01 and 25.62 agents, respectively). Fine-tuning
AADM with distillation and PPO (A3.2) lowered its MAE to 18.81. The SIRN variant that also uses the Teacher only for distillation
(A2.2) achieved lower MAE than direct AADM fine-tuning. This comparison
supports learning a residual policy over the frozen prior in this
setting. Removing SIRN's neighbor interaction (A3.3) raised MAE from
9.99 to 14.55, supporting the contribution of explicit neighbor
interactions to occupancy forecasting.

\FloatBarrier

\section{Future Work}
\label{sec:future-work}

The field data cover one station, with AOI occupancy as the sole
macroscopic training and validation target and one archived change in
connectivity. Broader evidence requires independent measurements and
cases across sites, demand conditions, and interventions. This includes
station and corridor layouts, pedestrian areas in public venues, and
changes to access or facility operations. Each case should specify the
decision of interest, the observable used to evaluate it, and the data
available before a forecast. These conditions make it possible to test
whether the same executable formulation transfers across tasks and
whether simulated responses agree with observed responses.

\subsection{Learning from richer observations}
\label{future:sec:supervision}

Occupancy constrains net population changes while leaving multiple
movement patterns compatible with the same counts. For operational
evaluation, a priority is to collect directional boundary counts, regional
velocity fields, and queue or waiting-time statistics. These measurements
can constrain different aspects of the same rollout without requiring
continuous identity links across the site. Where the research question
concerns local decisions or route choice, independently collected
trajectory samples provide a complementary check. Let $\mathcal V_m$ denote the observed space--time records
for measurement type $m$, $y^m_j$ the observed value, and
$\widehat y^m_j$ the corresponding statistic from a simulation. A general training
objective extends the current occupancy objective to
\begin{equation}
 \mathcal L_{\mathrm{obs}}=\sum_m \lambda_m
 \frac{\sum_{j\in\mathcal V_m}w^m_j\,
 d_m(\widehat y^m_j,y^m_j)}{\sum_{j\in\mathcal V_m}w^m_j}.
 \label{future:eq:multiobjective}
\end{equation}
Here $d_m$ is chosen for the measurement, $w^m_j$ represents observation
confidence, and $\lambda_m$ sets the importance of that signal. Each loss is
computed only on its own valid records. Normalizing by measurement scale and
tuning the weights on held-out data prevents dense sensors from automatically
dominating sparse ones. New measurements can constrain the same simulation
history through observation operators that match their spatial and temporal
support. Measurements of processes outside the current simulation would
also require extending its states, actions, or constraints. Additional
signals could train the OD Teacher when they can be expressed through
tile flows, supervise SIRN through expected
action probabilities, or supply PPO rewards from executed rollouts.

\paragraph{Local velocity fields.}
Suppose a sensor provides mean planar velocity $v^{\rm obs}_{z,t}$ in a
cell or region $z$. For current agent positions $s_{i,t}$, let
$\mathcal A_z(t)$ be the agents in $z$ and let $v_i(a)$ be the velocity
implied by legal action $a$, including zero velocity for WAIT. At a collected
scene, the policy's expected local velocity is
\begin{equation}
 \widehat v_{z,t}^{\rm prop}=
 \frac{\sum_{i\in\mathcal A_z(t)}\sum_{a\in\mathcal A_{i,t}}
 \pi_\psi(a\mid S_t)\,v_i(a)}{|\mathcal A_z(t)|},\qquad
 \mathcal L_v=\frac{1}{|\mathcal V_v|}\sum_{(z,t)\in\mathcal V_v}
 \Hub\!\left(\frac{\|\widehat v_{z,t}^{\rm prop}-v^{\rm obs}_{z,t}\|}{s_v}\right).
 \label{future:eq:velocity}
\end{equation}
The valid set $\mathcal V_v$ contains observed, nonempty regions, and $s_v$
is a fixed speed scale. This differentiable proposal-level loss can be added
to flow distillation to teach direction and speed within a tile. An
occupancy-weighted sum of Teacher edge displacements provides a corresponding
coarser velocity target. Because conflict resolution can change proposed
velocities, the same field should also be measured from executed movements.
Its error can enter the PPO reward at observation times, with rollout states
refreshed as the policy changes. Sensors and simulations must use the same
coordinate system, temporal interval, region, and treatment of stationary
agents. If observations provide only speed, the loss should compare speed
statistics rather than an unobserved direction.

\paragraph{Local collisions and interaction events.}
If annotations identify contacts or near-collisions in a region and time
window, the simulator can record an event with the same spatial, temporal,
and proximity definition. Let $C_{z,k}$ be the number of such events in
window $k$, and $\widehat C_{z,k}^{(r)}$ the count in stochastic rollout
$r$. A distributional objective can compare the mean simulated event rate
with the observed rate, for example using a Poisson deviance when its count
assumptions are appropriate:
\begin{equation}
 \widehat\lambda_{z,k}=\frac{1}{R}\sum_{r=1}^{R}\widehat C_{z,k}^{(r)},
 \qquad
 \mathcal L_{\rm event}=\sum_{(z,k)\in\mathcal V_C}
 \bigl[\widehat\lambda_{z,k}-C_{z,k}\log(\widehat\lambda_{z,k}+\epsilon)\bigr].
 \label{future:eq:event}
\end{equation}
Here $\epsilon>0$ stabilizes the logarithm. Since the executor produces discrete events, this loss can define a rollout-level PPO reward, with a
scene-level critic for credit assignment. A separate differentiable
distillation loss could match expected pairwise proximity from the agents'
action distributions, but would approximate joint execution and must be
checked against realized events. If the executor forbids physical collisions,
executed contacts are always zero and cannot supply a collision-frequency
training signal. In that case, rejected conflicting proposals or
near-collisions can be used only when the data contain a matching observable.
Observed contact, proximity, and rejected movement are different events.
Rare events require confidence-aware labels and balanced sampling, alongside
an occupancy objective so that predicting no events everywhere is not
rewarded as a complete solution.

\paragraph{Trajectory evidence for individual behavior.}
When a study needs to assess or improve agent-level fidelity, held-out
short tracks can test local decisions. Such evidence can supplement the rule-generated
prior in mechanism-focused studies. After time synchronization and map alignment, each
valid pair of consecutive positions gives an action class and, for MOVE, a
displacement label. For the real trajectory set $\mathcal D_R$, maximize the
conditional likelihood of the demonstrated actions:
\begin{equation}
 \mathcal L_{\rm track}=-\frac{1}{|\mathcal D_R|}
 \sum_{(i,t)\in\mathcal D_R}\log
 \pi_{\theta,\psi}(a^{\rm obs}_{i,t}\mid S^{\rm obs}_t).
 \label{future:eq:track}
\end{equation}
The observed scene $S^{\rm obs}_t$ contains the available agent and neighbor
states at the decision time. Invalid associations, occluded intervals, and
displacements outside the action support are masked or handled by an
explicit observation model. Pretrain AADM on simulated trajectories, then
fine-tune AADM and SIRN on real tracks while retaining the rule-based prior
and macroscopic losses. Complete paths also provide destination labels and
empirical tile-to-tile transitions for the OD Teacher. Evaluate held-out
agents and time periods using action likelihood, displacement and destination
accuracy, trajectory distributions, and the resulting regional outcomes.
Closed-loop tests must start from the same observed prefix and cannot refresh
the future agent positions. This distinguishes accurate next-step fitting
from realistic long-horizon behavior.

\paragraph{Other complementary measurements.}
Directional gate counts can supervise Teacher edge flows directly and resolve
balanced inflow and outflow that occupancy alone cannot distinguish. Facility
logs can supply queue lengths, service rates, dwell times, and departure times.
These signals can be compared with the corresponding executed events and
added as PPO rewards, or with differentiable expected flows where available.
When data record a complete event interval, its duration distribution can
supervise arrival and departure timing. Partially observed intervals require
an observation model that accounts for missing endpoints. Each proposed
signal should be evaluated on independent observations of the same quantity,
and on occupancy to measure whether joint training improves multiple tasks.

\subsection{Extension to road networks and city-scale flows}
\label{future:sec:scale}

\paragraph{Road traffic.}
The framework can model a vehicle as an agent whose state includes lane,
position, speed, route, and vehicle type~\cite{cityflow2019,lighthill1955}. A road graph supplies lanes,
turning permissions, speed limits, and intersection connectivity. AADM can
predict acceleration, braking, lane changes, and turning decisions, while
SIRN represents nearby vehicles and conflict points. The executor applies
lane connectivity, signal phases, vehicle dimensions, and admissible
motion. An OD Teacher defined on road segments can infer turning flows from
detector counts, with capacity constraints and signal timing. Loop detectors,
vehicle trajectories, signal logs, and travel-time observations provide
complementary supervision through Equation~\eqref{future:eq:multiobjective}.
Road topology restricts many route choices, although car-following, lane
changes, heterogeneous vehicle dynamics, and signal-controlled interactions
require vehicle-specific modeling. A suitable evaluation would compare
traffic counts, speeds, queues, and travel times on held-out periods and
changed road configurations.

\paragraph{City-scale simulation.}
At city scale, a zone-to-zone OD database can specify distributions of
origins, destinations, departure times, and travel modes. A hierarchical
representation would route agents between zones on a transport graph and
apply detailed local policies near stations, intersections, and other sites
where interaction matters. Aggregate link counts, travel times, and local
trajectories could jointly train the coarse OD and local decision models.
Where complete OD records are unavailable, OD distributions could instead
be estimated from partial counts and mobility samples~\cite{vanzuylen1980,vardi1996}, with uncertainty
carried into multiple simulated demand scenarios. Neighboring partitions
must exchange agents and preserve their identity, time, and destination
when crossing boundaries. The accuracy and computational cost of this
hierarchy should be compared with a fully detailed simulation on smaller
areas before scaling to an entire city.

\subsection{Additional research directions}

\paragraph{Transfer and adaptation.}
A shared policy could be pretrained across sites with varied layouts and
fine-tuned on a small number of local observations~\cite{tobin2017}. Map-relative features
and explicit legal-action masks provide a common interface, while a
site-specific Teacher adapts regional routing. Evaluation should hold out
entire sites or map configurations and compare zero-shot performance with
adaptation at several labeled-data budgets. This would establish which
behavior transfers and how much local calibration is needed.

\paragraph{Uncertainty and intervention evaluation.}
Stochastic decisions and uncertain demand can produce a distribution of
outcomes across repeated rollouts. Forecast intervals should be evaluated
for coverage and sharpness~\cite{lagllama2023,timesfm2024}, including during high-density periods and map
changes. For candidate interventions, paired rollouts with matched initial
conditions, demand, and random seeds can estimate differences in occupancy,
waiting time, or other declared objectives. Observed outcomes under actual
interventions would be needed to validate those counterfactual predictions.

\paragraph{Efficiency and reproducibility.}
Large deployments require measuring end-to-end runtime, memory, and scaling
with the number of agents, map size, and rollout length. Batching and bounded
neighbor search can be combined with multi-resolution simulation, provided
that changes in resolution preserve boundary flows and task metrics. Releasing
data partitions, training configurations, checkpoint selection, and the
mapping from executed histories to reported predictions would allow future
comparisons to match both inputs and evaluation support.

\section{Conclusion}
Neuro-Simulator models city crowd flows through probabilistic agent
decisions executed within a physically constrained environment.
Trajectory fragments initialize agent states, the map constrains their
movement, and scheduled demand changes the population. Rule-generated
actions provide an individual behavior prior, and macroscopic occupancy
guides its refinement through inferred transfers and executed outcomes.
This mechanism-based integration lets each source constrain a different
part of the same dynamics. Additional observations can be incorporated
by defining how to measure their counterparts in the simulation history.

In the evaluated AOI forecasting task, Neuro-Simulator achieves an MAE
of \MainOursMAE{} agents across the six horizons from 5 to 30 minutes,
compared with \MainExtraTreesMAE{} for ExtraTrees, the strongest baseline.
The relative reduction is \ExtraTreesReduction{} even when the direct predictor
uses scheduled demand and track summaries alongside historical counts.
The connectivity-change
experiment illustrates reuse of a frozen policy by updating the
executable map. The field evidence covers AOI occupancy at a single station. Other
macroscopic measurements and the accuracy of individual behavior require
independent observations suited to those questions.

We propose a paradigm shift in crowd prediction. Executable
probabilistic agent dynamics make it possible to ask what a crowd
will do under a specified scenario, and the measurements that matter
to the decision determine how the answer is validated. The current
study establishes a first case for this formulation. Its broader
value should be debated and tested across sites, applications, and
real operational changes, using matched observations of directional
flows, congestion, and waiting times where relevant. Such evidence
would clarify when the same dynamics generalize across scenarios and
when a task requires further supervision or a different behavioral model.

\section*{Acknowledgements}
GENG Xu designed the methodology, implemented the system, conducted the
experiments, and wrote the paper. XIA Yan contributed to implementation,
experiments, and system deployment. WANG Hao and LIU Min contributed to data
acquisition and visual data preprocessing. MA Ruifei contributed to system
deployment. QI Min contributed to data acquisition, coordination, and
management. TANG Zhoujin served as the principal investigator.

\providecommand{\referenceDOI}[1]{doi:\ \href{https://doi.org/#1}{\urlstyle{rm}\nolinkurl{#1}}}

\end{document}